\pdfoutput=1

\documentclass[10pt,twocolumn,letterpaper]{article}

\usepackage{cvpr}

\newcommand{\TODO}[1]{\textbf{\color{red}[TODO: #1]}}
\renewcommand{\TODO}[1]{}

\usepackage{microtype}

\DeclareMathOperator*{\argmin}{arg\,min}

\DeclareMathOperator{\sg}{sg}
\usepackage{bm}
\usepackage{multirow}
\usepackage{colortbl}
\definecolor{oursbg}{RGB}{226,240,217}%
\newcommand{\best}[1]{\textcolor{red}{#1}}
\newcommand{\secondbest}[1]{\textcolor{blue}{#1}}
\usepackage{algorithm}
\usepackage{algorithmic}

\definecolor{cvprblue}{rgb}{0.21,0.49,0.74}
\usepackage[pagebackref,breaklinks,colorlinks,allcolors=cvprblue]{hyperref}

\def\confName{CVPR}
\def\confYear{2027}

\title{From Actions to Consequences: Consequence-Grounded Action Latents with Test-Time Alignment for Robot Policies}

\author{%
Chupeng Liu\textsuperscript{1,2*},
Jialin Liu\textsuperscript{2*},
Buqing Nie\textsuperscript{2},
Runkai Zhao\textsuperscript{1},
Yinchen Tian\textsuperscript{2,3},
Yicheng Zhu\textsuperscript{2},\\
Haoxiang Yang\textsuperscript{2,4},
Zihao Yuan\textsuperscript{2,5},
Weidong Cai\textsuperscript{1\dag},
Guofeng Zhang\textsuperscript{2,6\dag},
Haomin Liu\textsuperscript{2}\\[0.6em]
{\normalsize
\begin{tabular}[t]{@{}c@{}}
\textsuperscript{1}The University of Sydney \quad
\textsuperscript{2}InSpatio \quad
\textsuperscript{3}Huazhong University of Science and Technology\\
\textsuperscript{4}Peking University \quad
\textsuperscript{5}Zhejiang University \quad
\textsuperscript{6}State Key Lab of CAD\&CG, Zhejiang University
\end{tabular}}
}

\begin{document}
\maketitle
\begingroup
\renewcommand{\thefootnote}{}%
\footnotetext{\textsuperscript{*}Equal contribution \quad \textsuperscript{\dag}Corresponding authors}%
\footnotetext{Contact: \texttt{\{chupeng.liu, tom.cai\}@sydney.edu.au}}%
\endgroup
\begin{abstract}
Generalist robot policies predict action chunks comprising commands that low-level controllers translate into motion.
Controller mismatch at deployment can cause identical commands to yield different physical consequences.
Correcting such deviations requires specifying intended action consequences and using feedback on realized consequences to adjust subsequent actions.
We propose a consequence-grounded action latent space for policy learning and reuse its learned connection to physical consequences at test time to compensate for deviations between intended and realized robot motion.
The Consequence-Grounded Action Encoder (CGAE) encodes action chunks into latents, with a jointly trained consequence predictor mapping them to realized end-effector motion and gripper state. Supervised by the frozen CGAE's latents, a policy's action expert is fine-tuned to ground its latent action space in intended physical consequences.
During rollout, Test-Time Consequence Alignment (TTCA) introduces a lightweight test-time adapter, which offsets the intended consequence by a learned compensation and maps the result back to the latent space.
Updating this adapter from the discrepancy between intended and realized consequences, with gradients backpropagated through the reused consequence predictor, compensates for controller mismatch in closed loop without modifying the policy.
On the four LIBERO suites under random controller perturbation, our method improves the average success of a representative WAM and VLA by 16.0 and 7.3 percentage points, respectively.
\end{abstract}

\section{Introduction}
\label{sec:intro}
\begin{figure}[t]
  \centering
  \includegraphics[width=\linewidth]{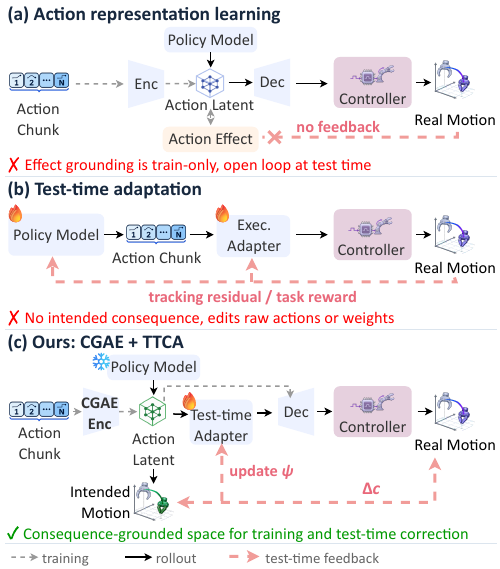}
  \caption{\textbf{Consequence grounding for both policy learning and test-time correction.}
  (a) Action representation learning grounds latents in action effects during training but omits consequence feedback at test time.
(b) Test-time adaptation corrects actions or updates policy weights without representing intended consequences.
(c) Our CGAE grounds action latents in consequences, and TTCA reuses this grounding for closed-loop correction.}
  \label{fig:teaser}
  \vspace{-15pt}
\end{figure}

Generalist robot policies, whether vision-language-action models (VLAs)~\cite{brohan2023rt2,kim2024openvla,black2024pi0,pi05,ghosh2024octo,liu2024rdt,li2024cogact,qu2025spatialvla,kim2025openvlaoft,bjorck2025gr00t,geminirobotics2025,bu2025univla,shukor2025smolvla,zheng2025xvla} or world action models (WAMs)~\cite{yuan2026fastwam,hu2025vpp,li2025uva,zhu2025uwm,liao2025genieenvisioner,shen2025videovla,bi2025motus,pai2025mimicvideo,kim2026cosmospolicy,li2026lingbotva,ye2026dreamzero}, predict action chunks~\cite{zhao2023act,chi2023diffusion} that low-level controllers translate into robot motion.
The resulting interaction changes the environment, yielding new observations and proprioception that condition subsequent policy predictions.
In this loop, predicted actions are controller-specific commands rather than their physical outcomes: the realized end-effector motion and gripper state, which we term \emph{consequences}.
When the deployment controller differs from the demonstration controller, identical actions can produce different consequences, a discrepancy that policy models alone do not capture.
Such controller mismatch, arising from variations in control gains, distinct controller implementations, or hardware aging
that shifts actuator parameters from their nominal values, can substantially degrade task success~\cite{lee2026space,zhao2026apex,lee2026taming}.

To move beyond raw command prediction, recent works rethink the action representation predicted by the policy.
While action tokenizers primarily compress action chunks via reconstruction objectives~\cite{pertsch2025fast,wang2025vqvla,zhou2025beast,lee2024vqbet,mete2024quest,wu2025discretepolicy,li2025star,liu2025faster}, more recent encoders tie action latents to the effects of actions, such as future visual dynamics or realized state changes~\cite{xu2026vidal,lin2026afce,xu2026edar}.
These representations encode intended action consequences for the policy, yet this grounding acts only as training supervision, as shown in \cref{fig:teaser}a.
As a result, latents are decoded into actions valid only under the demonstration controller, with no feedback to correct deviations caused by controller mismatch at deployment.

On the other hand, recent test-time adaptation methods use deployment feedback to compensate for execution errors, typically by correcting the executed actions~\cite{zhao2026apex,he2025asap,yuan2024policydecorator} or by updating policy weights online~\cite{lee2026taming,liu2026ttvla,bai2025evolvevla}.
Yet these methods operate outside the action representation, without explicitly encoding intended consequences to guide execution correction, as shown in \cref{fig:teaser}b.
SPACE~\cite{lee2026space} represents these outcomes as Cartesian end-effector displacements, which are mapped to controller-specific actions by a linear adapter calibrated on the target controller before deployment.
It builds on the controller-independent semantics of physical consequences, which can be computed offline and measured through proprioception at deployment.
However, predicting consequences instead of executable actions makes execution entirely dependent on an external adapter that fails when uncalibrated or inaccurate.
This raises a central question: \emph{How can an action representation preserve executability, capture intended consequences, and enable test-time adaptation?}

We address this question by learning
a consequence-grounded action latent space for policy learning and reusing this grounding at test time to compensate for deviations between intended and realized motion, as shown in \cref{fig:teaser}c. To capture intended consequences without sacrificing executability, we propose the \emph{Consequence-Grounded Action Encoder} (CGAE), which encodes action chunks into latents grounded by a jointly trained predictor of realized end-effector motion and gripper state.
With CGAE frozen, we fine-tune the pretrained policy's action expert in this latent space, keeping its architecture unchanged.
To further correct controller mismatch at test time without modifying the policy, \emph{Test-Time Consequence Alignment} (TTCA) introduces a lightweight test-time adapter, which offsets the intended consequence by a learned compensation and maps the result back to the latent space.
After each execution horizon, the adapter is updated from the discrepancy between the intended and realized consequences.
Gradients are backpropagated through the frozen consequence predictor, which serves as a differentiable surrogate for the controller, extending the representation's learned consequence grounding to guide test-time correction.
Our contributions are as follows:
\begin{itemize}
    \item We propose a Consequence-Grounded Action Encoder (CGAE) that grounds action latents in physical consequences while keeping them executable, and retains its predictor for differentiable test-time correction.
    \item We introduce Test-Time Consequence Alignment (TTCA), which uses execution feedback to update a lightweight test-time adapter to improve robustness to controller mismatch.
    \item We conduct experiments on LIBERO~\cite{liu2023libero} under controller perturbation and raise the average success rate of a representative WAM and VLA by 16.0 and 7.3 percentage points, respectively.
\end{itemize}

\section{Related work}
\label{sec:related_work}

\begin{figure*}[t]
  \centering
  \includegraphics[width=\linewidth]{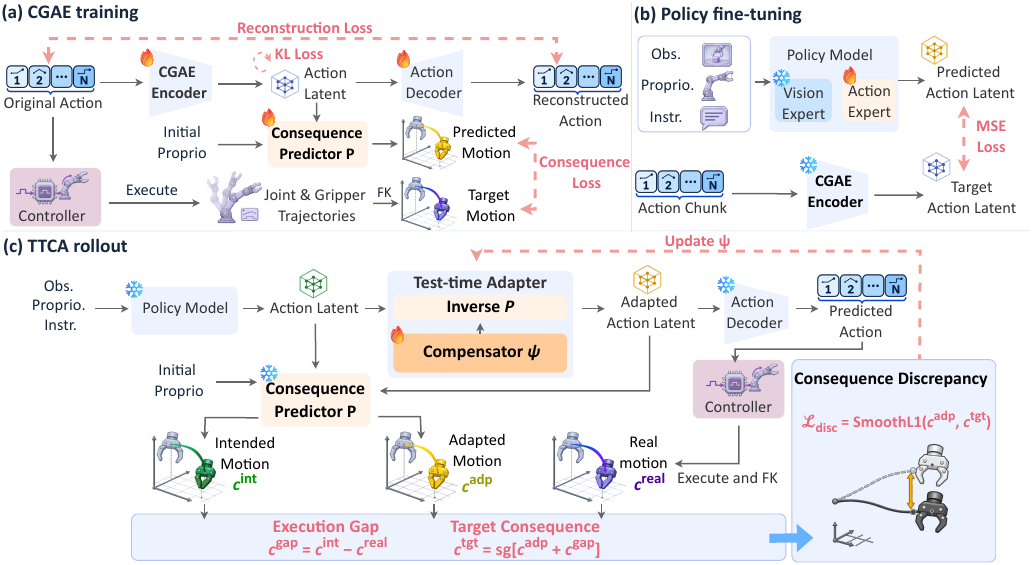}
  \caption{\textbf{Overview of our framework.}
  We first train a \textbf{Consequence-Grounded Action Encoder (CGAE)} and decoder jointly with a consequence predictor $P$, supervised by nominal consequences computed from recorded trajectories via forward kinematics.
The policy's action expert is then fine-tuned on action latents from the frozen encoder.
During rollout, \textbf{Test-Time Consequence Alignment (TTCA)} uses the compensator $\psi$ of a test-time adapter to correct the intended consequence, and updates $\psi$ after each execution horizon $h$ from the discrepancy between intended and realized consequences.}
  \label{fig:framework}
  \vspace{-10pt}
\end{figure*}

\subsection{Action representations for robot policies}
Action representations abstract raw action chunks~\cite{zhao2023act,chi2023diffusion} into compact tokens or latents that generalist policies, including VLAs~\cite{brohan2023rt2,kim2024openvla,black2024pi0,pi05,wen2024tinyvla} and WAMs~\cite{yuan2026fastwam,cheang2024gr2,guo2024pad,cen2025worldvla}, predict and decode into commands for low-level controllers.
Existing methods differ in what supervises the representation.
Reconstruction-based tokenizers compress chunks~\cite{pertsch2025fast,wang2025vqvla,zhou2025beast,zheng2024prise}, encoding actions without modeling their physical outcomes.
Effect-grounded encoders instead tie latents to these outcomes~\cite{xu2026edar}, such as future visual dynamics~\cite{xu2026vidal} or realized state changes~\cite{lin2026afce}, or infer latent actions from visual changes in action-free videos~\cite{ye2025lapa}.
However, this grounding is typically confined to training. At deployment, latents are decoded into actions without reusing it for closed-loop correction.
CGAE follows the effect-grounded line but retains its consequence predictor, reusing it at test time as a differentiable mapping from action latents to physical consequences.

\subsection{Test-time adaptation for robot policies}
Test-time adaptation uses deployment data or interaction feedback to handle shifts between training and deployment.
Some methods improve task completion, adapting policies with task-progress rewards~\cite{liu2026ttvla,bai2025evolvevla} or online residual learning~\cite{yuan2024policydecorator}, or steering frozen ones through value- or verifier-guided selection~\cite{nakamoto2024vgps,kwok2025robomonkey}, latent-noise reinforcement learning~\cite{wagenmaker2025dsrl}, and guided chunk sampling~\cite{liu2024bid,black2025rtc}.
Others target the gap between action and realized motion under controller mismatch, which can distort policy evaluation~\cite{li2024simpler} and motivates robustness benchmarks~\cite{fei2025liberoplus,zhang2026robotwinphys,lee2026taming}.
They correct actions through adaptive execution layers~\cite{zhao2026apex} or delta-action models~\cite{he2025asap}, or update the action expert from execution residuals~\cite{lee2026taming}. SPACE~\cite{lee2026space} predicts end-effector displacements and converts them into robot actions via a pre-calibrated linear adapter.
Drawing on iterative learning control~\cite{arimoto1984bettering}, our TTCA instead extends its consequence grounding to map the discrepancy between intended and realized consequences back to action latents, without policy updates or prior calibration.

\section{Methodology}
\label{sec:methodology}
We ground a policy's action latent space in the physical consequences of its actions and reuse this grounding at test time to compensate for deviations between intended and realized motion (\cref{fig:framework}).
We formalize consequences in \cref{sec:prelim}, establish the grounding with CGAE in \cref{sec:conseq}, and exploit it with TTCA in \cref{sec:ttac}.

\subsection{Preliminaries}
\label{sec:prelim}
Given observations $\mathbf{o}_0$, proprioception $\mathbf{p}_0$, and a language instruction $\ell$, a policy $\pi$ predicts a chunk of \emph{target actions} $\mathbf{a}_{1:T}$ specifying desired end-effector motion and gripper commands, which a low-level controller $\Phi_{\theta}$ turns into realized joint and gripper trajectories:
\begin{equation}
\begin{aligned}
\mathbf{a}_{1:T}&=\pi(\mathbf{o}_0,\mathbf{p}_0,\ell),\\
(\mathbf{q}_{1:T},\mathbf{g}_{1:T})&=\Phi_{\theta}(\mathbf{a}_{1:T};\mathbf{s}_0),
\end{aligned}
\label{eq:execution}
\end{equation}
where $\mathbf{q}_t\in\mathbb{R}^{7}$ contains the arm-joint angles, $\mathbf{g}_t\in\mathbb{R}^{2}$ contains the gripper-finger positions, $\mathbf{s}_0$ is the initial robot--environment state, and $\theta$ denotes controller and dynamics parameters.
We define the \emph{consequence} of the chunk as the realized end-effector motion together with the gripper state, obtained from the joint trajectories by forward kinematics (FK):
\begin{equation}
\begin{aligned}
\mathbf{c}_{1:T}&=\bigl(\mathbf{c}_{\mathrm{t}},\;\mathbf{c}_{\mathrm{r}},\;\mathbf{g}_{1:T}\bigr)\in\mathbb{R}^{T\times8},\\
(\mathbf{c}_{\mathrm{t}},\mathbf{c}_{\mathrm{r}})&=\mathrm{FK}(\mathbf{q}_{1:T};\mathbf{q}_0),
\end{aligned}
\label{eq:consequence}
\end{equation}
where $\mathbf{c}_{\mathrm{t}},\mathbf{c}_{\mathrm{r}}\in\mathbb{R}^{T\times3}$ are the translational and rotational components, each row giving the end-effector translation and rotation vector at one step relative to the pose at $\mathbf{q}_0$, both expressed in the initial end-effector frame.
Execution yields new observations and proprioception that condition the next policy prediction.

\subsection{Consequence-Grounded Action Encoder}
\label{sec:conseq}

\paragraph{Action autoencoder.}
We implement the action encoder $\mathrm{Enc}$ and decoder $\mathrm{Dec}$ as multilayer perceptrons (MLPs).
Given a normalized action chunk $\mathbf{a}_{1:T}\in\mathbb{R}^{T\times7}$, the encoder predicts a diagonal Gaussian posterior~\cite{kingma2013vae}, and the decoder reconstructs the chunk from a sampled latent:
\begin{equation}
\begin{aligned}
(\bm{\mu},\bm{\sigma})&=\mathrm{Enc}(\mathbf{a}_{1:T}),\\
\hat{\mathbf{a}}_{1:T}&=\mathrm{Dec}(\mathbf{z}),
\end{aligned}
\label{eq:action_encoding}
\end{equation}
where $\mathbf{z}=\bm{\mu}+\bm{\sigma}\odot\bm{\epsilon}\in\mathbb{R}^{T\times7}$ and $\bm{\epsilon}\sim\mathcal{N}(\mathbf{0},\mathbf{I})$, with $\bm{\mu}$ and $\bm{\sigma}$ the posterior mean and standard deviation.
We use an $\ell_1$ reconstruction loss and Kullback--Leibler (KL) regularization:
\begin{equation}
\begin{aligned}
\mathcal{L}_{\mathrm{rec}}&=\frac{1}{T}\sum_{t=1}^{T}\|\hat{\mathbf{a}}_t-\mathbf{a}_t\|_1,\\
\mathcal{L}_{\mathrm{KL}}&=\frac{1}{T}\sum_{t=1}^{T}\mathrm{KL}\bigl(\mathcal{N}(\bm{\mu}_t,\bm{\sigma}_t^{2})\,\big\|\,\mathcal{N}(\mathbf{0},\mathbf{I})\bigr).
\end{aligned}
\label{eq:autoencoder_losses}
\end{equation}
The KL term regularizes the posterior toward $\mathcal{N}(\mathbf{0},\mathbf{I})$. Together, these losses encourage a continuous latent representation that preserves the target actions in each chunk.

\paragraph{Consequence grounding.}
Reconstruction alone does not ground latents in execution consequences.
We therefore jointly train $\mathrm{Enc}$ and $\mathrm{Dec}$ with an auxiliary MLP predictor $P$ that maps action latents to realized robot motion.
The predictor concatenates the flattened latent $\mathbf{z}$ with the normalized initial robot state $\mathbf{p}_0\in\mathbb{R}^{8}$ to predict the full consequence sequence:
\begin{equation}
\hat{\mathbf{c}}_{1:T}=P(\mathbf{z},\mathbf{p}_0)\in\mathbb{R}^{T\times8}.
\label{eq:consequence_prediction}
\end{equation}
We compute consequence labels offline from recorded joint and gripper trajectories using \cref{eq:consequence}, without additional controller rollouts or differentiation through $\Phi_{\theta}$.
These labels represent nominal execution outcomes and serve as fixed references across deployment controllers.
We supervise $P$ with:
\begin{equation}
\mathcal{L}_{\mathrm{cons}}=\operatorname{SmoothL1}\big(\mathcal{N}_{c}(\hat{\mathbf{c}}_{1:T}),\mathcal{N}_{c}(\mathbf{c}_{1:T})\big),
\label{eq:cons_loss}
\end{equation}
where $\mathcal{N}_{c}$ standardizes each consequence dimension using training-set statistics, and the loss is averaged over steps and dimensions.
Gradients propagate through the sampled $\mathbf{z}$ into $\mathrm{Enc}$, encouraging the latent to capture execution outcomes.

\paragraph{Training and policy integration.}
We jointly train $\mathrm{Enc}$, $\mathrm{Dec}$, and $P$ with:
\begin{equation}
\mathcal{L}=\mathcal{L}_{\mathrm{rec}}+\lambda_{\mathrm{KL}}\mathcal{L}_{\mathrm{KL}}+\lambda_c\mathcal{L}_{\mathrm{cons}},
\label{eq:total_loss}
\end{equation}
where $\lambda_{\mathrm{KL}}$ and $\lambda_c$ are fixed loss weights.
With $\mathrm{Enc}$ and $\mathrm{Dec}$ frozen, we fine-tune only the policy's action expert under its original flow-matching objective~\cite{lipman2022flowmatching}, using normalized $\mathbf{z}$ as clean samples.
The latent matches the original action shape, allowing the policy to retain its inputs and pretrained action projections.
At rollout, the frozen $\mathrm{Dec}$ decodes de-normalized latents into executable actions, while the frozen $P$ guides latent adaptation through TTCA (\cref{sec:ttac}).

\subsection{TTCA rollout}
\label{sec:ttac}
Under controller mismatch, the realized consequence of an action deviates from the intended one predicted by $P$.
Test-Time Consequence Alignment (TTCA) reuses the frozen $P$ to turn this discrepancy into corrections of the action latent, without modifying the policy.

\paragraph{Test-time adapter.}
The adapter combines a linear compensator with parameters $\psi$, updated from the intended--realized discrepancy, and an inversion of $P$ that maps the compensated consequence back to the latent space.
Let $\mathbf{c}^{\mathrm{int}}=P(\mathbf{z}_0,\mathbf{p}_0)$ denote the intended consequence of the policy latent $\mathbf{z}_0$, where $\mathbf{p}_0$ is the initial robot state.
The compensator defines a compensation $\Delta\mathbf{c}=(\Delta\mathbf{c}_{\mathrm{t}},\Delta\mathbf{c}_{\mathrm{r}},\mathbf{0})\in\mathbb{R}^{T\times8}$ with the same translational, rotational, and gripper components as the consequence in \cref{eq:consequence}, leaving the gripper state unchanged:
\begin{equation}
\Delta\mathbf{c}_{k}=\mathrm{Linear}_{k}\big(\mathbf{c}^{\mathrm{int}}_{k};\psi\big),\qquad k\in\{\mathrm{t},\mathrm{r}\},
\label{eq:adapter}
\end{equation}
where $\mathrm{Linear}_{k}$ is a linear map parameterized by $\psi$ whose gains are bounded by $\gamma$.
With $\psi$ initialized to zero, the rollout starts with the un-adapted policy latent.
We compute the latent $\mathbf{z}^{\star}$ whose predicted consequence matches the compensated target $\mathbf{c}^{\mathrm{int}}+\Delta\mathbf{c}$ by numerically inverting the frozen predictor $P$:
\begin{equation}
\mathbf{z}^{\star}
(\psi)=\argmin_{\mathbf{z}}\;\big\|P(\mathbf{z},\mathbf{p}_0)_{1:h}-\big(\mathbf{c}^{\mathrm{int}}+\Delta\mathbf{c}(\psi)\big)_{1:h}\big\|_2^{2},
\label{eq:projection}
\end{equation}
where $h$ is the execution horizon and the norm is taken over the translational and rotational dimensions after standardization by $\mathcal{N}_c$. The remaining $T-h$ steps are discarded at re-planning and do not enter the objective.
We approximate \cref{eq:projection} with $K$ gradient steps from $\mathbf{z}_0$, clipping each dimension of compensation ($\mathbf{z}-\mathbf{z}_0$) to $[-\delta,\delta]$ after every step.
The adapted latent is decoded into the action $\mathbf{a}=\mathrm{Dec}(\mathbf{z}^{\star})$, with the gripper command kept from the un-adapted latent $\mathbf{z}_0$.

\newsavebox{\tabonebox}
\newlength{\tabonewidth}
\setcounter{dbltopnumber}{3}
\renewcommand{\dbltopfraction}{0.9}

\begin{table*}[t]
  \centering
  \small
  \setlength{\tabcolsep}{4pt}
  \setlength{\abovecaptionskip}{0pt}
  \setlength{\belowcaptionskip}{2pt}
  \caption{\textbf{Comparison on controller-perturbed LIBERO.}
Entries are success rates (\%), given as mean $\pm$ standard deviation over three perturbation seeds.
$\Delta$ is the change in average success relative to the vanilla policy of each group.
\best{Red} marks the best result and \secondbest{blue} the second best.
On both policies, our method ranks first in average success.}
  \label{tab:main_results}
  \def\tabonebody{%
    \toprule
    Method & Backbone & Spatial & Goal & Object & LIBERO-10 & Avg. & $\Delta$ \\
    \midrule
    Vanilla FastWAM                  & \multirow{6}{*}{FastWAM~\cite{yuan2026fastwam}} & $39.87 \pm 5.00$ & $61.33 \pm 7.40$ & $82.33 \pm 7.22$ & $55.80 \pm 5.79$ & $59.83 \pm 2.41$ & -- \\
    FAST~\cite{pertsch2025fast}      &                         & $45.87 \pm 3.93$ & $54.80 \pm 9.95$ & $82.60 \pm 6.30$  & $56.27 \pm 3.80$ & $59.88 \pm 1.75$ & $+0.05$ \\
    VQ-VLA~\cite{wang2025vqvla}      &                         & $39.73 \pm 3.92$ & $57.47 \pm 1.15$ & $82.13 \pm 7.86$  & $48.13 \pm 1.40$ & $56.87 \pm 3.40$ & $-2.97$ \\
    AFCE~\cite{lin2026afce}          &                         & $46.40 \pm 4.23$ & $54.40 \pm 7.53$ & $61.27 \pm 10.44$ & $39.33 \pm 6.91$ & $50.35 \pm 5.30$ & $-9.48$ \\
    \rowcolor{oursbg}
    Ours (CGAE only)                 &                         & $\secondbest{58.13} \pm 4.73$ & $\secondbest{65.67} \pm 6.50$ & $\secondbest{90.27} \pm 6.62$ & $\secondbest{72.73} \pm 2.34$ & $\secondbest{71.70} \pm 2.13$ & $\secondbest{+11.87}$ \\
    \rowcolor{oursbg}
    Ours (CGAE\,+\,TTCA)             &                         & $\best{58.40} \pm 9.80$ & $\best{67.60} \pm 5.00$ & $\best{95.93} \pm 2.23$ & $\best{81.27} \pm 5.01$ & $\best{75.80} \pm 2.05$ & $\best{+15.97}$ \\
    \midrule
    \midrule
    Vanilla $\pi_{0.5}$              & \multirow{6}{*}{$\pi_{0.5}$~\cite{pi05}} & $51.07 \pm 4.64$ & $69.07 \pm 5.94$ & $77.47 \pm 10.23$ & $63.00 \pm 5.02$ & $65.15 \pm 1.49$ & -- \\
    FAST~\cite{pertsch2025fast}      &                         & $48.20 \pm 4.41$ & $65.13 \pm 5.59$ & $76.67 \pm 8.49$  & $58.33 \pm 3.67$ & $62.08 \pm 2.53$ & $-3.07$ \\
    VQ-VLA~\cite{wang2025vqvla}      &                         & $47.00 \pm 4.58$ & $64.53 \pm 6.10$ & $76.27 \pm 8.02$  & $58.73 \pm 3.10$ & $61.63 \pm 3.11$ & $-3.52$ \\
    AFCE~\cite{lin2026afce}          &                         & $55.87 \pm 4.24$ & $67.27 \pm 6.05$ & $75.20 \pm 8.55$  & $60.20 \pm 4.69$ & $64.63 \pm 3.74$ & $-0.52$ \\
    \rowcolor{oursbg}
    Ours (CGAE only)                 &                         & $\secondbest{58.73} \pm 7.76$ & $\secondbest{73.53} \pm 3.24$ & $\best{83.80} \pm 11.00$ & $\secondbest{68.73} \pm 1.62$ & $\secondbest{71.20} \pm 3.35$ & $\secondbest{+6.05}$ \\
    \rowcolor{oursbg}
    Ours (CGAE\,+\,TTCA)             &                         & $\best{61.00} \pm 3.30$ & $\best{78.67} \pm 2.77$ & $\secondbest{81.13} \pm 2.01$  & $\best{68.93} \pm 3.70$ & $\best{72.43} \pm 2.94$ & $\best{+7.28}$ \\
    \bottomrule}%
  \setlength{\tabcolsep}{0pt}%
  \sbox{\tabonebox}{\begin{tabular}{lccccccc}\tabonebody\end{tabular}}%
  \setlength{\tabcolsep}{\dimexpr(\textwidth-\wd\tabonebox-8pt)/14\relax}%
  \begin{tabular}{@{\hspace{4pt}}lccccccc@{\hspace{4pt}}}\tabonebody\end{tabular}
  \vspace{-10pt}
\end{table*}

\begin{table*}[t]
  \centering
  \small
  \setlength{\tabcolsep}{5pt}
  \setlength{\abovecaptionskip}{0pt}
  \setlength{\belowcaptionskip}{2pt}
  \caption{\textbf{Results on standard LIBERO without controller perturbation.}
  Entries are success rates (\%), given as mean $\pm$ standard deviation over three seeds.
  Our method preserves the performance of the vanilla FastWAM under the nominal controller.}
  \label{tab:standard_libero}
  \begin{tabular*}{\textwidth}{@{\hspace{\tabcolsep}\extracolsep{\fill}}lccccc}
    \toprule
    Method & Spatial & Goal & Object & LIBERO-10 & Avg. \\
    \midrule
    FastWAM & $92.60 \pm 0.87$ & $\best{96.47} \pm 0.50$ & $\best{99.40} \pm 0.00$ & $92.67 \pm 1.72$ & $\secondbest{95.28} \pm 0.24$ \\
    + CGAE   & $\best{94.20} \pm 0.92$ & $\secondbest{95.87} \pm 2.53$ & $\secondbest{98.67} \pm 0.31$ & $\best{93.40} \pm 1.71$ & $\best{95.53} \pm 1.18$ \\
    + CGAE + TTCA &$\secondbest{93.40} \pm 0.20$ & $95.60 \pm 0.72$ & $98.40 \pm 0.72$ & $\secondbest{93.33} \pm 3.19$ & $95.18 \pm 0.80$ \\
    \bottomrule
  \end{tabular*}
  \vspace{-10pt}
\end{table*}

\begin{table*}[t]
  \centering
  \small
  \setlength{\tabcolsep}{5pt}
  \setlength{\abovecaptionskip}{0pt}
  \setlength{\belowcaptionskip}{2pt}
  \caption{\textbf{Results on standard LIBERO without controller perturbation.}
  Entries are success rates (\%), given as mean $\pm$ standard deviation over three seeds.
  Our method preserves the performance of the vanilla $\pi_{0.5}$ under the nominal controller.}
  \label{tab:standard_libero_pi_0.5}
  \begin{tabular*}{\textwidth}{@{\hspace{\tabcolsep}\extracolsep{\fill}}lccccc}
    \toprule
    Method & Spatial & Goal & Object & LIBERO-10 & Avg. \\
    \midrule
    $\pi_{0.5}$ & $98.27 \pm 0.61$ & $96.93 \pm 0.42$ & $\best{98.73} \pm 0.50$ & $92.07 \pm 1.03$ & $\secondbest{96.50} \pm 0.43$ \\
    + CGAE   & $\best{98.53} \pm 0.31$ & $\best{98.87} \pm 0.31$ & $\secondbest{96.67} \pm 1.17$ & $\best{93.87} \pm 0.70$ & $\best{96.98} \pm 0.54$ \\
    + CGAE + TTCA &$\secondbest{98.33} \pm 0.31$ & $\secondbest{97.00} \pm 0.69$ & $96.07 \pm 0.64$ & $\secondbest{93.40} \pm 1.11$ & $96.20 \pm 0.17$ \\
    \bottomrule
  \end{tabular*}
  \vspace{-15pt}
\end{table*}

\begin{table}[t]
  \centering
  \small
  \setlength{\tabcolsep}{3pt}
  \setlength{\abovecaptionskip}{0pt}
  \setlength{\belowcaptionskip}{2pt}
  \caption{\textbf{TTCA Rollout latency.}
  Wall-clock time per action chunk (ms). CGAE and +TTCA are the total times without and with adaptation.
  Decode covers the latent projection and decoding that precede each action, and Update is the adapter update from the previous chunk's feedback.}
  \label{tab:latency}
  \begin{tabular*}{\linewidth}{@{\hspace{\tabcolsep}\extracolsep{\fill}}lcccc}
    \toprule
    & \multicolumn{2}{c}{Total (ms)} & \multicolumn{2}{c}{TTCA overhead (ms)} \\
    \cmidrule{2-3}\cmidrule{4-5}
    Policy & CGAE & +TTCA & Decode & Update \\
    \midrule
    FastWAM     & 520.4 & 542.3 & 3.4 & 18.5 \\
    $\pi_{0.5}$ & 77.8  & 98.7  & 3.2 & 17.7 \\
    \bottomrule
  \end{tabular*}
  \vspace{-15pt}
\end{table}

\paragraph{Consequence discrepancy.}
Let $\mathbf{c}^{\mathrm{adp}}=P(\mathbf{z}^{\star},\mathbf{p}_0)$ be the consequence predicted from the adapted latent $\mathbf{z}^{\star}$.
The action chunk $\mathbf{a}$ is executed by the low-level controller for $h$ steps, and FK of the recorded joint and gripper states gives $\mathbf{c}^{\mathrm{real}}_{1:h}$ via \cref{eq:consequence}.
To recover the intended motion, we apply an Iterative Learning Control (ILC) style correction by adding the intended--realized gap to the adapted prediction:
\begin{equation}
\mathbf{c}^{\mathrm{tgt}}_{1:h}=\sg\!\big[\mathbf{c}^{\mathrm{adp}}_{1:h}+\big(\mathbf{c}^{\mathrm{int}}_{1:h}-\mathbf{c}^{\mathrm{real}}_{1:h}\big)\big],
\label{eq:target}
\end{equation}
where $\sg[\cdot]$ denotes stop-gradient.
Writing $\tilde{\mathbf{c}}=\mathcal{N}_c(\mathbf{c})$ for the normalized consequence restricted to the translational and rotational dimensions, we update $\psi$ after each executed chunk by minimizing:
\begin{equation}
\mathcal{L}_{\mathrm{disc}}(\psi)=\operatorname{SmoothL1}\Big(\tilde{\mathbf{c}}^{\mathrm{adp}}_{1:h}(\psi),\,\tilde{\mathbf{c}}^{\mathrm{tgt}}_{1:h}\Big),
\label{eq:disc_loss}
\end{equation}
where $\tilde{\mathbf{c}}^{\mathrm{adp}}(\psi)=\mathcal{N}_c\big(P(\mathbf{z}^{\star}(\psi),\mathbf{p}_0)\big)$.
The gradient reaches $\psi$ by backpropagating through the frozen $P$ and the $K$ unrolled projection steps of \cref{eq:projection}. $P$ acts as a differentiable surrogate for the non-differentiable controller execution.
$\psi$ persists across episodes of the same task.

\section{Experiments and results}
\label{sec:experiment}

\subsection{Experimental setup}
We evaluate on the four LIBERO suites~\cite{liu2023libero} under controller perturbation, applying our method to FastWAM~\cite{yuan2026fastwam} and $\pi_{0.5}$~\cite{pi05} as representative WAM and VLA policies, respectively.
Policies are trained on the original demonstrations collected with the nominal controller.
Informed by RoboTwin-Phys~\cite{zhang2026robotwinphys}, each perturbation alters only the mapping from policy actions to arm motion, scaling the controller stiffness ($0.47$--$2.0\times$), joint damping ($1.3$--$3.9\times$), and translation and rotation commands ($0.65$--$1.40\times$), rotating the translation frame by up to $15^{\circ}$, and adding a command dead-zone, saturation, and a delay of up to two control steps, while objects and gripper commands stay nominal (details in the supplementary material).
Each task receives one randomly sampled perturbation, held fixed across multiple rollouts.
Each reported success rate is the mean $\pm$ standard deviation over three independently sampled perturbation sets, with 50 rollouts per task.
Results under different perturbation magnitudes are provided in the supplementary material.
All training and rollout experiments are conducted on 8 NVIDIA A800 GPUs.

\begin{figure*}[p]
  \begin{minipage}[c][\textheight][s]{\textwidth}
  \centering
  \includegraphics[width=\textwidth]{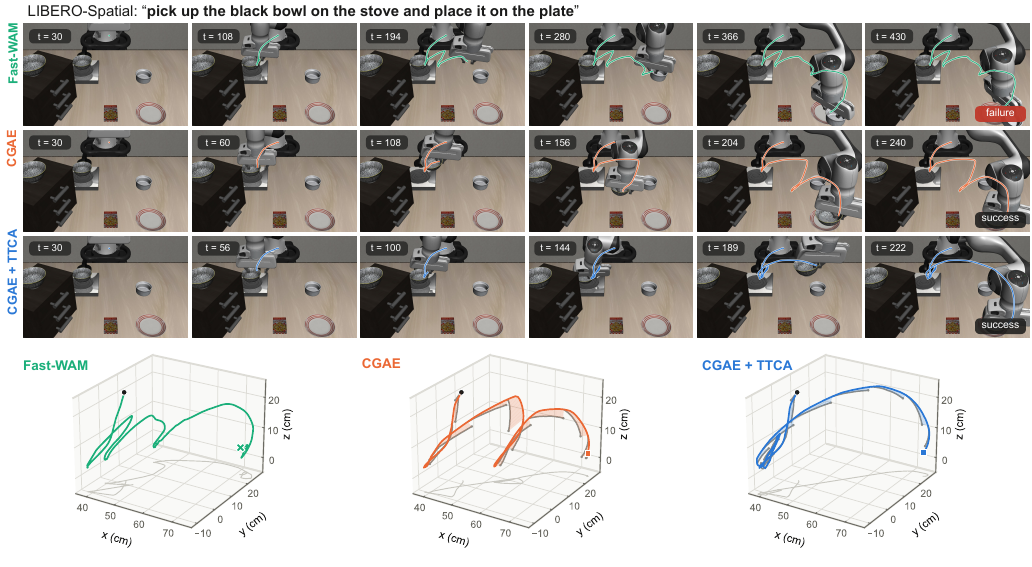}\\[2pt]
  {\small (a) FastWAM}\par
  \vfill
  \includegraphics[width=\textwidth]{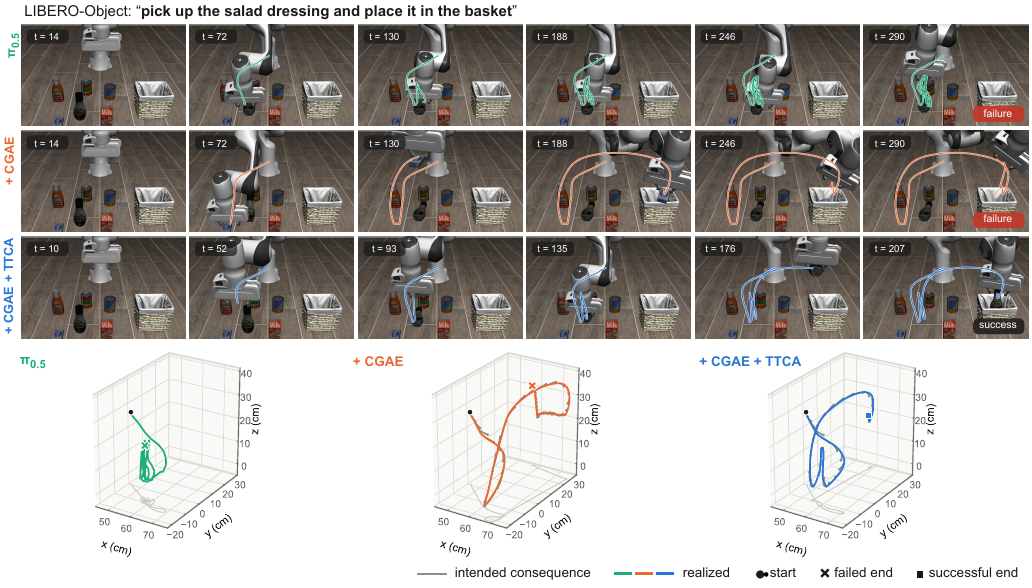}\\[2pt]
  {\small (b) $\pi_{0.5}$}\par
  \vfill
  \caption{\textbf{Qualitative comparison under controller perturbation} on (a) FastWAM and (b) $\pi_{0.5}$.
  Top: rollout frames overlaid with the end-effector trace. Bottom: the corresponding end-effector trajectories.
  Gray lines show the intended consequence of each executed action chunk, and colored lines the realized motion.
  Both vanilla policies fail, whereas CGAE\,+\,TTCA succeeds in both cases. CGAE alone succeeds in (a) and fails in (b), highlighting the role of TTCA in task completion.}
  \label{fig:vis}
  \end{minipage}
\end{figure*}

\begin{figure*}[t]
  \centering
  \includegraphics[width=\textwidth]{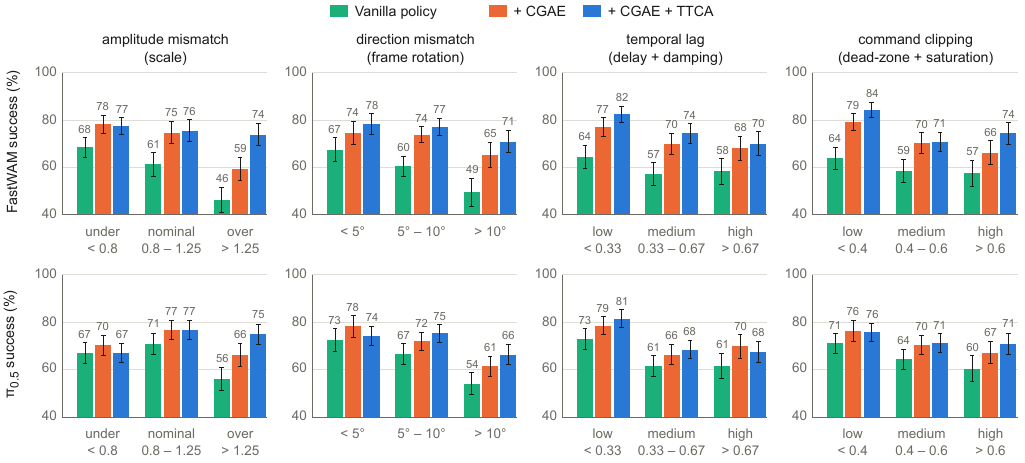}
  \caption{\textbf{Success rate by perturbation type} on FastWAM (top) and $\pi_{0.5}$ (bottom).
  Tasks are binned by the magnitude of one perturbation type at a time, and the other perturbations differ across the tasks in each bin.
  Bars show group means and error bars the standard error.
  Our method improves over the vanilla policy in most groups.}
  \label{fig:group_effects}
  \vspace{-10pt}
\end{figure*}

\begin{table*}[t]
  \centering
  \small
  \setlength{\tabcolsep}{5pt}
  \setlength{\abovecaptionskip}{0pt}
  \setlength{\belowcaptionskip}{3pt}
  \caption{\textbf{Component ablation on FastWAM under controller perturbation.}
  Starting from the vanilla policy, we progressively add the action encoder (reconstruction and KL losses only), the consequence loss (full CGAE), and TTCA rollout.}
  \label{tab:ablation}
  \begin{lrbox}{\tabonebox}
  \begin{tabular}{cccccccc}
    \toprule
    Action Encoder & ConseqLoss & TTCA & Spatial & Goal & Object & LIBERO-10 & Avg. \\
    \midrule
     &            &            & $39.87 \pm 5.00$ & $61.33 \pm 7.40$ & $82.33 \pm 7.22$ & $55.80 \pm 5.79$ & $59.83 \pm 2.41$ \\
     \checkmark   &            &            & $43.47 \pm 5.11$ & $62.80 \pm 6.04$ & $84.53 \pm 6.01$ & $57.80 \pm 4.78$ & $62.15 \pm 2.23$ \\
    \checkmark   & \checkmark &            & $\secondbest{58.13} \pm 4.73$ & $\secondbest{65.67} \pm 6.50$ & $\secondbest{90.27} \pm 6.62$ & $\secondbest{72.73} \pm 2.34$ & $\secondbest{71.70} \pm 2.13$ \\
    \checkmark   & \checkmark & \checkmark & $\best{58.40} \pm 9.80$ & $\best{67.60} \pm 5.00$ & $\best{95.93} \pm 2.23$ & $\best{81.27} \pm 5.01$ & $\best{75.80} \pm 2.05$ \\
    \bottomrule
  \end{tabular}
  \end{lrbox}
  \global\tabonewidth=\wd\tabonebox
  \usebox{\tabonebox}
  \vspace{-5pt}
\end{table*}

\begin{table*}[t]
  \centering
  \small
  \setlength{\tabcolsep}{4.5pt}
  \setlength{\abovecaptionskip}{0pt}
  \setlength{\belowcaptionskip}{3pt}
  \caption{\textbf{Component ablation on $\pi_{0.5}$ under controller perturbation.}
  Rows follow the same order as in \cref{tab:ablation}.}
  \label{tab:ablation_v2}
  \begin{tabular*}{\tabonewidth}{@{\hspace{\tabcolsep}\extracolsep{\fill}}cccccccc}
    \toprule
    Action Encoder & ConseqLoss & TTCA & Spatial & Goal & Object & LIBERO-10 & Avg. \\
    \midrule
                 &            &            & $51.07 \pm 4.64$ & $69.07 \pm 5.94$ & $77.47 \pm 10.23$ & $63.00 \pm 5.02$ & $65.15 \pm 1.49$ \\
    \checkmark   &            &            & $53.40 \pm 6.10$ & $70.87 \pm 4.56$ & $79.53 \pm 9.68$  & $64.80 \pm 3.75$ & $67.15 \pm 2.56$ \\
    \checkmark   & \checkmark &            & $\secondbest{58.73} \pm 7.76$ & $\secondbest{73.53} \pm 3.24$ & $\best{83.80} \pm 11.00$ & $\secondbest{68.73} \pm 1.62$ & $\secondbest{71.20} \pm 3.35$ \\
    \checkmark   & \checkmark & \checkmark & $\best{61.00} \pm 3.30$ & $\best{78.67} \pm 2.77$ & $\secondbest{81.13} \pm 2.01$  & $\best{68.93} \pm 3.70$ & $\best{72.43} \pm 2.94$ \\
    \bottomrule
  \end{tabular*}
  \vspace{-10pt}
\end{table*}

\subsection{Implementation details}
The CGAE encoder, decoder, and consequence predictor are three-hidden-layer MLPs of width 768.
One CGAE is trained per policy on the original demonstrations of all four suites for 30 epochs, using chunks of $T{=}32$ for FastWAM and $T{=}10$ for $\pi_{0.5}$.
At rollout, FastWAM and $\pi_{0.5}$ execute $h{=}10$ and $h{=}5$ steps of each chunk before re-planning.
The vanilla policies are the released LIBERO checkpoints, evaluated without further training.
FAST~\cite{pertsch2025fast}, VQ-VLA~\cite{wang2025vqvla} and AFCE~\cite{lin2026afce} replace CGAE on both policies under the same fine-tuning recipe without TTCA at deployment.
All methods are evaluated under the same three perturbation sets.
The compensator $\psi$ is reset to zero for each task and carried across its 50 rollouts, all of which count toward the reported success rate.
Fine-tuning recipe, optimizer settings, loss weights, and TTCA hyperparameters are provided in the supplementary material.

\begin{table*}[t]
  \centering
  \small
  \setlength{\tabcolsep}{3pt}
  \setlength{\abovecaptionskip}{0pt}
  \setlength{\belowcaptionskip}{3pt}
  \caption{\textbf{Compensated-variable ablation on FastWAM under controller perturbation.}
  Variants apply the compensator \(\psi\) to different variables.
  Compensating the intended consequence performs best on all four suites.}
  \label{tab:ttca_variants}
  \begin{tabular*}{\tabonewidth}{@{\hspace{\tabcolsep}\extracolsep{\fill}}lccccc}
    \toprule
    Compensated variable & Spatial & Goal & Object & LIBERO-10 & Avg. \\
    \midrule
    Decoded action $\mathbf{a}$ & $52.47 \pm 9.74$ & $53.13 \pm 13.48$ & $\secondbest{89.47} \pm 1.63$ & $\secondbest{67.40} \pm 6.13$ & $65.62 \pm 3.89$ \\
    Action latent $\mathbf{z}_0$ & $\secondbest{55.33} \pm 9.52$ & $\secondbest{61.27} \pm 9.50$  & $89.13 \pm 3.00$ & $61.00 \pm 6.63$ & $\secondbest{66.68} \pm 2.63$ \\
    Intended conseq. $\mathbf{c}^{\mathrm{int}}$ (Ours) & $\best{58.40} \pm 9.80$ & $\best{67.60} \pm 5.00$ & $\best{95.93} \pm 2.23$  & $\best{81.27} \pm 5.01$ & $\best{75.80} \pm 2.05$ \\
    \bottomrule
  \end{tabular*}
  \vspace{-5pt}
\end{table*}

\begin{table*}[t]
  \centering
  \small
  \setlength{\tabcolsep}{3pt}
  \setlength{\abovecaptionskip}{0pt}
  \setlength{\belowcaptionskip}{3pt}
  \caption{\textbf{Adapter-capacity ablation on FastWAM under controller perturbation.}
  The number of compensator parameters has little effect on success rate. The default compensator has 76 parameters.}
  \label{tab:adapter_capacity}
  \begin{tabular*}{\tabonewidth}{@{\hspace{\tabcolsep}\extracolsep{\fill}}cccccc}
    \toprule
    \#Params & Spatial & Goal & Object & LIBERO-10 & Avg. \\
    \midrule
    12 & $57.33 \pm 7.90$ & $\secondbest{67.40} \pm 5.25$ & $94.07 \pm 3.35$ & $79.20 \pm 5.39$ & $74.50 \pm 1.81$ \\
    22 & $\best{58.73} \pm 7.71$ & $66.47 \pm 6.42$ & $\secondbest{94.73} \pm 2.53$ & $\secondbest{80.07} \pm 4.90$ & $\secondbest{75.00} \pm 1.70$ \\
    76 & $\secondbest{58.40} \pm 9.80$ & $\best{67.60} \pm 5.00$ & $\best{95.93} \pm 2.23$ & $\best{81.27} \pm 5.01$ & $\best{75.80} \pm 2.05$ \\
    \bottomrule
  \end{tabular*}
  \vspace{-5pt}
\end{table*}

\subsection{Quantitative results}
As shown in \cref{tab:main_results}, we compare action representations under controller perturbation.
Reconstruction-based FAST~\cite{pertsch2025fast} and VQ-VLA~\cite{wang2025vqvla} lack explicit consequence grounding and bring no gain over vanilla policies.
AFCE~\cite{lin2026afce}, which jointly encodes actions, recorded future responses, and visual changes, matches vanilla $\pi_{0.5}$ but degrades substantially on FastWAM, where the representation and decoder are learned jointly over longer chunks.
CGAE instead grounds action latents in physical consequences, improving both policies across all suites.
TTCA reuses this grounding to correct execution using feedback, further improving average success.
The smaller gain on $\pi_{0.5}$ may stem from robustness acquired through diverse real-robot pretraining, consistent with its higher vanilla success under perturbation.
On standard LIBERO, our method preserves vanilla performance on both backbones (\cref{tab:standard_libero,tab:standard_libero_pi_0.5}).
TTCA's overhead is independent of policy size (\cref{tab:latency}): only about 3\,ms precedes each action, while the roughly 18\,ms adapter update uses only feedback from the previous chunk and can overlap with policy inference.

\subsection{Qualitative details}
As shown in \cref{fig:vis}, we compare rollouts on LIBERO-Spatial and LIBERO-Object under controller perturbation.
Both vanilla policies fail, repeatedly descending or retracting above the object, as identical actions produce unintended motion without feedback on the deviation.
CGAE yields coherent reach--transport motions but misses the grasp on $\pi_{0.5}$, whereas TTCA preserves these motions and succeeds in both cases, compensating for deviations without disrupting the policy's motion plan.
\cref{fig:group_effects} breaks down success by perturbation type.
CGAE improves the vanilla policy across perturbation types, suggesting that consequence grounding is not tied to a particular one.
TTCA adds the most when the controller over-scales motion, by about 14 and 9 points on FastWAM and $\pi_{0.5}$.

\subsection{Ablations}

\noindent\textbf{Component contributions.}
We evaluate the contributions of action autoencoding, consequence supervision, and TTCA on FastWAM and $\pi_{0.5}$, as shown in \cref{tab:ablation,tab:ablation_v2}.
With reconstruction and KL losses alone, the autoencoder improves average success by 2.32 and 2.00 percentage points, respectively.
Consequence supervision yields larger gains of 9.55 and 4.05 points, and reusing this grounding through TTCA adds a further 4.10 and 1.23 points.
These results support consequence grounding for robust policy learning and its reuse for closed-loop correction at deployment.

\noindent\textbf{Compensated variable.}
We compare the variables to which the compensator \(\psi\) is applied, as shown in \cref{tab:ttca_variants}.
All variants share the same adapter structure and alignment objective. The first variant applies \(\psi\) to decoded actions \(\mathbf{a}\), with gradients through \(\mathrm{Enc}\) and \(P\). The second variant applies \(\psi\) to action latents \(\mathbf{z}_0\), with gradients through \(P\). Ours applies \(\psi\) to intended consequences \(\mathbf{c}^{\mathrm{int}}\), with gradients through \(P\) and the projection in \cref{eq:projection}.
Implementation details of each variant are in the supplementary material.
Compensating the intended consequence performs best.
Correcting \(\mathbf{c}^{\mathrm{int}}\) addresses controller mismatch in the same coordinates as the measured error, whereas corrections to \(\mathbf{a}\) or \(\mathbf{z}_0\) are learned indirectly through \(P\).
Consequences thus make policy intent and execution feedback directly comparable and enable CGAE's learned grounding to guide test-time correction.

\noindent\textbf{Adapter capacity.}
We vary the number of compensator parameters, as shown in \cref{tab:adapter_capacity}, with implementation details in the supplementary material.
Reducing the default 76-parameter compensator to 22 or 12 parameters lowers average success by at most 1.3 points, less than the standard deviation across perturbation seeds.
Adapter capacity is therefore not the limiting factor.
These results suggest that, expressed in consequences, controller mismatch takes a compact form that even a 12-parameter compensator \(\psi\) can largely capture, which allows the adapter to remain lightweight.

\section{Conclusion and future work}
\label{sec:conclusion}
We presented a consequence-grounded action representation that unifies policy learning and test-time correction.
CGAE grounds action latents in intended physical consequences while preserving executable commands, and TTCA reuses the frozen consequence predictor to correct intended--realized discrepancies without updating policy weights.
On controller-perturbed LIBERO, our method improves average success by 16.0 and 7.3 percentage points on FastWAM and $\pi_{0.5}$, respectively.
As adapter capacity has little effect in our ablations, future work will focus on structural improvements, conditioning compensation on robot state and execution history to better address state-dependent and temporal effects, such as actuation delay and saturation.
We will also extend consequence alignment to sim-to-real transfer, where policies trained in simulation encounter unseen controllers and dynamics in the real world.

{
    \small
    \bibliographystyle{ieeenat_fullname}
    \bibliography{main}

\begin{thebibliography}{63}
\providecommand{\natexlab}[1]{#1}
\providecommand{\url}[1]{\texttt{#1}}
\expandafter\ifx\csname urlstyle\endcsname\relax
  \providecommand{\doi}[1]{doi: #1}\else
  \providecommand{\doi}{doi: \begingroup \urlstyle{rm}\Url}\fi

\bibitem[Arimoto et~al.(1984)Arimoto, Kawamura, and
  Miyazaki]{arimoto1984bettering}
Suguru Arimoto, Sadao Kawamura, and Fumio Miyazaki.
\newblock Bettering operation of robots by learning.
\newblock \emph{Journal of Robotic Systems}, 1\penalty0 (2):\penalty0 123--140,
  1984.

\bibitem[Bai et~al.(2025)Bai, Gao, and Shou]{bai2025evolvevla}
Zechen Bai, Chen Gao, and Mike~Zheng Shou.
\newblock {EVOLVE-VLA}: Test-time training from environment feedback for
  vision-language-action models.
\newblock \emph{arXiv preprint arXiv:2512.14666}, 2025.

\bibitem[Bi et~al.(2025)Bi, Tan, Xie, Wang, Huang, Liu, Zhao, Feng, Xiang,
  Rong, Zhao, Liu, Su, Ma, Su, and Zhu]{bi2025motus}
Hongzhe Bi, Hengkai Tan, Shenghao Xie, Zeyuan Wang, Shuhe Huang, Haitian Liu,
  Ruowen Zhao, Yao Feng, Chendong Xiang, Yinze Rong, Hongyan Zhao, Hanyu Liu,
  Zhizhong Su, Lei Ma, Hang Su, and Jun Zhu.
\newblock Motus: A unified latent action world model.
\newblock \emph{arXiv preprint arXiv:2512.13030}, 2025.

\bibitem[Bjorck et~al.(2025)Bjorck, Casta{\~n}eda, Cherniadev, Da,
  et~al.]{bjorck2025gr00t}
Johan Bjorck, Fernando Casta{\~n}eda, Nikita Cherniadev, Xingye Da, et~al.
\newblock {GR00T N1}: An open foundation model for generalist humanoid robots.
\newblock \emph{arXiv preprint arXiv:2503.14734}, 2025.

\bibitem[Black et~al.(2024)Black, Brown, Driess, et~al.]{black2024pi0}
Kevin Black, Noah Brown, Danny Driess, et~al.
\newblock $\pi_0$: A vision-language-action flow model for general robot
  control.
\newblock \emph{arXiv preprint arXiv:2410.24164}, 2024.

\bibitem[Black et~al.(2026)Black, Galliker, and Levine]{black2025rtc}
Kevin Black, Manuel~Y. Galliker, and Sergey Levine.
\newblock Real-time execution of action chunking flow policies.
\newblock In \emph{Advances in Neural Information Processing Systems}, 2026.

\bibitem[Bu et~al.(2025)Bu, Yang, Cai, Gao, Ren, Yao, Luo, and
  Li]{bu2025univla}
Qingwen Bu, Yanting Yang, Jisong Cai, Shenyuan Gao, Guanghui Ren, Maoqing Yao,
  Ping Luo, and Hongyang Li.
\newblock Learning to act anywhere with task-centric latent actions.
\newblock In \emph{Robotics: Science and Systems}, 2025.

\bibitem[Cen et~al.(2025)Cen, Yu, Yuan, Jiang, Huang, Guo, Li, Song, Luo, Wang,
  Zhao, and Chen]{cen2025worldvla}
Jun Cen, Chaohui Yu, Hangjie Yuan, Yuming Jiang, Siteng Huang, Jiayan Guo, Xin
  Li, Yibing Song, Hao Luo, Fan Wang, Deli Zhao, and Hao Chen.
\newblock {WorldVLA}: Towards autoregressive action world model.
\newblock \emph{arXiv preprint arXiv:2506.21539}, 2025.

\bibitem[Cheang et~al.(2024)Cheang, Chen, Jing, Kong, Li, Li, Liu, Wu, Xu,
  Yang, Zhang, and Zhu]{cheang2024gr2}
Chi-Lam Cheang, Guangzeng Chen, Ya Jing, Tao Kong, Hang Li, Yifeng Li, Yuxiao
  Liu, Hongtao Wu, Jiafeng Xu, Yichu Yang, Hanbo Zhang, and Minzhao Zhu.
\newblock {GR-2}: A generative video-language-action model with web-scale
  knowledge for robot manipulation.
\newblock \emph{arXiv preprint arXiv:2410.06158}, 2024.

\bibitem[Chi et~al.(2023)Chi, Feng, Du, Xu, Cousineau, Burchfiel, and
  Song]{chi2023diffusion}
Cheng Chi, Siyuan Feng, Yilun Du, Zhenjia Xu, Eric Cousineau, Benjamin
  Burchfiel, and Shuran Song.
\newblock Diffusion policy: Visuomotor policy learning via action diffusion.
\newblock In \emph{Robotics: Science and Systems}, 2023.

\bibitem[Fei et~al.(2025)]{fei2025liberoplus}
Senyu Fei et~al.
\newblock {LIBERO-Plus}: In-depth robustness analysis of vision-language-action
  models.
\newblock \emph{arXiv preprint arXiv:2510.13626}, 2025.

\bibitem[{Gemini Robotics Team} et~al.(2025){Gemini Robotics Team}, Abeyruwan,
  Ainslie, Alayrac, et~al.]{geminirobotics2025}
{Gemini Robotics Team}, Saminda Abeyruwan, Joshua Ainslie, Jean-Baptiste
  Alayrac, et~al.
\newblock Gemini Robotics: Bringing {AI} into the physical world.
\newblock \emph{arXiv preprint arXiv:2503.20020}, 2025.

\bibitem[Guo et~al.(2024)Guo, Hu, Zhang, Wang, Chen, Lu, and Chen]{guo2024pad}
Yanjiang Guo, Yucheng Hu, Jianke Zhang, Yen-Jen Wang, Xiaoyu Chen, Chaochao Lu,
  and Jianyu Chen.
\newblock Prediction with action: Visual policy learning via joint denoising
  process.
\newblock In \emph{Advances in Neural Information Processing Systems}, 2024.

\bibitem[He et~al.(2025)He, Gao, Xiao, Zhang, Wang, Wang, Luo, He, Sobanbabu,
  Pan, Yi, Qu, Kitani, Hodgins, Fan, Zhu, Liu, and Shi]{he2025asap}
Tairan He, Jiawei Gao, Wenli Xiao, Yuanhang Zhang, Zi Wang, Jiashun Wang,
  Zhengyi Luo, Guanqi He, Nikhil Sobanbabu, Chaoyi Pan, Zeji Yi, Guannan Qu,
  Kris Kitani, Jessica Hodgins, Linxi Fan, Yuke Zhu, Changliu Liu, and Guanya
  Shi.
\newblock {ASAP}: Aligning simulation and real-world physics for learning agile
  humanoid whole-body skills.
\newblock In \emph{Robotics: Science and Systems}, 2025.

\bibitem[Hu et~al.(2025)Hu, Guo, Wang, Chen, Wang, Zhang, Sreenath, Lu, and
  Chen]{hu2025vpp}
Yucheng Hu, Yanjiang Guo, Pengchao Wang, Xiaoyu Chen, Yen-Jen Wang, Jianke
  Zhang, Koushil Sreenath, Chaochao Lu, and Jianyu Chen.
\newblock Video prediction policy: A generalist robot policy with predictive
  visual representations.
\newblock In \emph{International Conference on Machine Learning}, 2025.

\bibitem[Kim et~al.(2025{\natexlab{a}})Kim, Finn, and Liang]{kim2025openvlaoft}
Moo~Jin Kim, Chelsea Finn, and Percy Liang.
\newblock Fine-tuning vision-language-action models: Optimizing speed and
  success.
\newblock In \emph{Robotics: Science and Systems}, 2025{\natexlab{a}}.

\bibitem[Kim et~al.(2025{\natexlab{b}})Kim, Pertsch, Karamcheti,
  et~al.]{kim2024openvla}
Moo~Jin Kim, Karl Pertsch, Siddharth Karamcheti, et~al.
\newblock {OpenVLA}: An open-source vision-language-action model.
\newblock In \emph{Conference on Robot Learning}, 2025{\natexlab{b}}.

\bibitem[Kim et~al.(2026)Kim, Gao, Lin, Lin, Ge, Lam, Liang, Song, Liu, Finn,
  and Gu]{kim2026cosmospolicy}
Moo~Jin Kim, Yihuai Gao, Tsung-Yi Lin, Yen-Chen Lin, Yunhao Ge, Grace Lam,
  Percy Liang, Shuran Song, Ming-Yu Liu, Chelsea Finn, and Jinwei Gu.
\newblock Cosmos Policy: Fine-tuning video models for visuomotor control and
  planning.
\newblock \emph{arXiv preprint arXiv:2601.16163}, 2026.

\bibitem[Kingma and Welling(2013)]{kingma2013vae}
Diederik~P. Kingma and Max Welling.
\newblock Auto-encoding variational {Bayes}.
\newblock \emph{arXiv preprint arXiv:1312.6114}, 2013.

\bibitem[Kwok et~al.(2025)Kwok, Agia, Sinha, Foutter, Li, Stoica, Mirhoseini,
  and Pavone]{kwok2025robomonkey}
Jacky Kwok, Christopher Agia, Rohan Sinha, Matt Foutter, Shulu Li, Ion Stoica,
  Azalia Mirhoseini, and Marco Pavone.
\newblock {RoboMonkey}: Scaling test-time sampling and verification for
  vision-language-action models.
\newblock \emph{arXiv preprint arXiv:2506.17811}, 2025.

\bibitem[Lee et~al.(2026{\natexlab{a}})Lee, Jeon, Jeong, Kim, and
  Lee]{lee2026space}
Haeone Lee, Byeongguk Jeon, Suchae Jeong, Jian Kim, and Kimin Lee.
\newblock {SPACE}: Enabling learning from cross-robot data toward generalist
  policies.
\newblock \emph{arXiv preprint arXiv:2606.24049}, 2026{\natexlab{a}}.

\bibitem[Lee et~al.(2024)Lee, Wang, Etukuru, Kim, Shafiullah, and
  Pinto]{lee2024vqbet}
Seungjae Lee, Yibin Wang, Haritheja Etukuru, H.~Jin Kim, Nur Muhammad~Mahi
  Shafiullah, and Lerrel Pinto.
\newblock Behavior generation with latent actions.
\newblock In \emph{International Conference on Machine Learning}, 2024.

\bibitem[Lee et~al.(2026{\natexlab{b}})Lee, Baek, Won, Kim, Kang, Baek, Laptev,
  and Kwak]{lee2026taming}
Sohyun Lee, Yoonjae Baek, Jaesang Won, Jinnyeong Kim, Hyunwoo Kang, Seung-Hwan
  Baek, Ivan Laptev, and Suha Kwak.
\newblock Taming {VLAs} under robot execution errors: Self-compensation and
  stress testing.
\newblock \emph{arXiv preprint arXiv:2609.37334}, 2026{\natexlab{b}}.

\bibitem[Li et~al.(2025{\natexlab{a}})Li, Lv, Shao, Deng, Li, Hao, and
  Nie]{li2025star}
Hao Li, Qi Lv, Rui Shao, Xiang Deng, Yinchuan Li, Jianye Hao, and Liqiang Nie.
\newblock {STAR}: Learning diverse robot skill abstractions through
  rotation-augmented vector quantization.
\newblock In \emph{International Conference on Machine Learning},
  2025{\natexlab{a}}.

\bibitem[Li et~al.(2026)Li, Zhang, Luo, Yang, Wang, Han, Yu, Gao, Xue, Zhu,
  Shen, and Xu]{li2026lingbotva}
Lin Li, Qihang Zhang, Yiming Luo, Shuai Yang, Ruilin Wang, Fei Han, Mingrui Yu,
  Zelin Gao, Nan Xue, Xing Zhu, Yujun Shen, and Yinghao Xu.
\newblock Causal world modeling for robot control.
\newblock \emph{arXiv preprint arXiv:2601.21998}, 2026.

\bibitem[Li et~al.(2024)Li, Liang, Wang, Luo, Chen, Liao, Wei, Deng, Xu, Zhang,
  Wang, Liu, Fu, Bao, Chen, Shi, Yang, and Guo]{li2024cogact}
Qixiu Li, Yaobo Liang, Zeyu Wang, Lin Luo, Xi Chen, Mozheng Liao, Fangyun Wei,
  Yu Deng, Sicheng Xu, Yizhong Zhang, Xiaofan Wang, Bei Liu, Jianlong Fu,
  Jianmin Bao, Dong Chen, Yuanchun Shi, Jiaolong Yang, and Baining Guo.
\newblock {CogACT}: A foundational vision-language-action model for synergizing
  cognition and action in robotic manipulation.
\newblock \emph{arXiv preprint arXiv:2411.19650}, 2024.

\bibitem[Li et~al.(2025{\natexlab{b}})Li, Gao, Sadigh, and Song]{li2025uva}
Shuang Li, Yihuai Gao, Dorsa Sadigh, and Shuran Song.
\newblock Unified video action model.
\newblock \emph{arXiv preprint arXiv:2503.00200}, 2025{\natexlab{b}}.

\bibitem[Li et~al.(2025{\natexlab{c}})Li, Hsu, Gu, et~al.]{li2024simpler}
Xuanlin Li, Kyle Hsu, Jiayuan Gu, et~al.
\newblock Evaluating real-world robot manipulation policies in simulation.
\newblock In \emph{Conference on Robot Learning}, 2025{\natexlab{c}}.

\bibitem[Liao et~al.(2025)Liao, Zhou, Huang, Yang, Chen, Jiang, Hu, Cai, Liu,
  Luo, Chen, Yan, Yao, and Ren]{liao2025genieenvisioner}
Yue Liao, Pengfei Zhou, Siyuan Huang, Donglin Yang, Shengcong Chen, Yuxin
  Jiang, Yue Hu, Jingbin Cai, Si Liu, Jianlan Luo, Liliang Chen, Shuicheng Yan,
  Maoqing Yao, and Guanghui Ren.
\newblock Genie Envisioner: A unified world foundation platform for robotic
  manipulation.
\newblock \emph{arXiv preprint arXiv:2508.05635}, 2025.

\bibitem[Lin et~al.(2026)Lin, Zhou, Lin, et~al.]{lin2026afce}
Min Lin, Bokai Zhou, Jianqi Lin, et~al.
\newblock Beyond actions: Learning future operation targets for
  vision-language-action models.
\newblock \emph{arXiv preprint arXiv:2610.13212}, 2026.

\bibitem[Lipman et~al.(2022)Lipman, Chen, Ben-Hamu, Nickel, and
  Le]{lipman2022flowmatching}
Yaron Lipman, Ricky T.~Q. Chen, Heli Ben-Hamu, Maximilian Nickel, and Matt Le.
\newblock Flow matching for generative modeling.
\newblock \emph{arXiv preprint arXiv:2210.02747}, 2022.

\bibitem[Liu et~al.(2023)Liu, Zhu, Gao, Feng, Liu, Zhu, and
  Stone]{liu2023libero}
Bo Liu, Yifeng Zhu, Chongkai Gao, Yihao Feng, Qiang Liu, Yuke Zhu, and Peter
  Stone.
\newblock {LIBERO}: Benchmarking knowledge transfer for lifelong robot
  learning.
\newblock In \emph{Advances in Neural Information Processing Systems}, 2023.

\bibitem[Liu et~al.(2026)]{liu2026ttvla}
Changyu Liu et~al.
\newblock On-the-fly {VLA} adaptation via test-time reinforcement learning.
\newblock \emph{arXiv preprint arXiv:2601.06748}, 2026.

\bibitem[Liu et~al.(2024{\natexlab{a}})Liu, Wu, Li, Tan, Chen, Wang, Xu, Su,
  and Zhu]{liu2024rdt}
Songming Liu, Lingxuan Wu, Bangguo Li, Hengkai Tan, Huayu Chen, Zhengyi Wang,
  Ke Xu, Hang Su, and Jun Zhu.
\newblock {RDT-1B}: A diffusion foundation model for bimanual manipulation.
\newblock \emph{arXiv preprint arXiv:2410.07864}, 2024{\natexlab{a}}.

\bibitem[Liu et~al.(2024{\natexlab{b}})Liu, Hamid, Xie, Lee, Du, and
  Finn]{liu2024bid}
Yuejiang Liu, Jubayer~Ibn Hamid, Annie Xie, Yoonho Lee, Maximilian Du, and
  Chelsea Finn.
\newblock Bidirectional decoding: Improving action chunking via guided
  test-time sampling.
\newblock \emph{arXiv preprint arXiv:2408.17355}, 2024{\natexlab{b}}.

\bibitem[Liu et~al.(2025)Liu, Zhang, Dong, Ye, Yuan, Yu, Yin, Lu, Shi, Yu,
  Zheng, Jiang, Gong, Qiu, and Zhao]{liu2025faster}
Yicheng Liu, Shiduo Zhang, Zibin Dong, Baijun Ye, Tianyuan Yuan, Xiaopeng Yu,
  Linqi Yin, Chenhao Lu, Junhao Shi, Luca Jiang-Tao Yu, Liangtao Zheng, Tao
  Jiang, Jingjing Gong, Xipeng Qiu, and Hang Zhao.
\newblock {FASTer}: Toward efficient autoregressive vision language action
  modeling via neural action tokenization.
\newblock \emph{arXiv preprint arXiv:2512.04952}, 2025.

\bibitem[Mete et~al.(2024)Mete, Xue, Wilcox, Chen, and Garg]{mete2024quest}
Atharva Mete, Haotian Xue, Albert Wilcox, Yongxin Chen, and Animesh Garg.
\newblock {QueST}: Self-supervised skill abstractions for learning continuous
  control.
\newblock \emph{arXiv preprint arXiv:2407.15840}, 2024.

\bibitem[Nakamoto et~al.(2025)Nakamoto, Mees, Kumar, and
  Levine]{nakamoto2024vgps}
Mitsuhiko Nakamoto, Oier Mees, Aviral Kumar, and Sergey Levine.
\newblock Steering your generalists: Improving robotic foundation models via
  value guidance.
\newblock In \emph{Conference on Robot Learning}, 2025.

\bibitem[{Octo Model Team} et~al.(2024){Octo Model Team}, Ghosh, Walke,
  Pertsch, Black, Mees, Dasari, Hejna, Kreiman, Xu, Luo, Tan, Chen, Sanketi,
  Vuong, Xiao, Sadigh, Finn, and Levine]{ghosh2024octo}
{Octo Model Team}, Dibya Ghosh, Homer Walke, Karl Pertsch, Kevin Black, Oier
  Mees, Sudeep Dasari, Joey Hejna, Tobias Kreiman, Charles Xu, Jianlan Luo,
  You~Liang Tan, Lawrence~Yunliang Chen, Pannag Sanketi, Quan Vuong, Ted Xiao,
  Dorsa Sadigh, Chelsea Finn, and Sergey Levine.
\newblock Octo: An open-source generalist robot policy.
\newblock \emph{arXiv preprint arXiv:2405.12213}, 2024.

\bibitem[Pai et~al.(2025)Pai, Achenbach, Montesinos, Forrai, Mees, and
  Nava]{pai2025mimicvideo}
Jonas Pai, Liam Achenbach, Victoriano Montesinos, Benedek Forrai, Oier Mees,
  and Elvis Nava.
\newblock mimic-video: Video-action models for generalizable robot control
  beyond {VLAs}.
\newblock \emph{arXiv preprint arXiv:2512.15692}, 2025.

\bibitem[Pertsch et~al.(2025)Pertsch, Stachowicz, Ichter, Driess, Nair, Vuong,
  Mees, Finn, and Levine]{pertsch2025fast}
Karl Pertsch, Kyle Stachowicz, Brian Ichter, Danny Driess, Suraj Nair, Quan
  Vuong, Oier Mees, Chelsea Finn, and Sergey Levine.
\newblock {FAST}: Efficient action tokenization for vision-language-action
  models.
\newblock \emph{arXiv preprint arXiv:2501.09747}, 2025.

\bibitem[{Physical Intelligence} et~al.(2025)]{pi05}
{Physical Intelligence} et~al.
\newblock $\pi_{0.5}$: A vision-language-action model with open-world
  generalization.
\newblock \emph{arXiv preprint arXiv:2504.16054}, 2025.

\bibitem[Qu et~al.(2025)Qu, Song, Chen, Yao, Ye, Gu, Wang, Ding, Zhao, Wang,
  and Li]{qu2025spatialvla}
Delin Qu, Haoming Song, Qizhi Chen, Yuanqi Yao, Xinyi Ye, Jiayuan Gu, Zhigang
  Wang, Yan Ding, Bin Zhao, Dong Wang, and Xuelong Li.
\newblock {SpatialVLA}: Exploring spatial representations for
  visual-language-action models.
\newblock In \emph{Robotics: Science and Systems}, 2025.

\bibitem[Shen et~al.(2025)Shen, Wei, Du, Liang, Lu, Yang, Zheng, and
  Guo]{shen2025videovla}
Yichao Shen, Fangyun Wei, Zhiying Du, Yaobo Liang, Yan Lu, Jiaolong Yang,
  Nanning Zheng, and Baining Guo.
\newblock {VideoVLA}: Video generators can be generalizable robot manipulators.
\newblock In \emph{Advances in Neural Information Processing Systems}, 2025.

\bibitem[Shukor et~al.(2025)Shukor, Aubakirova, Capuano, Kooijmans, Palma,
  Zouitine, Aractingi, Pascal, Russi, Marafioti, Alibert, Cord, Wolf, and
  Cadene]{shukor2025smolvla}
Mustafa Shukor, Dana Aubakirova, Francesco Capuano, Pepijn Kooijmans, Steven
  Palma, Adil Zouitine, Michel Aractingi, Caroline Pascal, Martino Russi,
  Andres Marafioti, Simon Alibert, Matthieu Cord, Thomas Wolf, and Remi Cadene.
\newblock {SmolVLA}: A vision-language-action model for affordable and
  efficient robotics.
\newblock \emph{arXiv preprint arXiv:2506.01844}, 2025.

\bibitem[Wagenmaker et~al.(2025)Wagenmaker, Nakamoto, Zhang, Park, Yagoub,
  Nagabandi, Gupta, and Levine]{wagenmaker2025dsrl}
Andrew Wagenmaker, Mitsuhiko Nakamoto, Yunchu Zhang, Seohong Park, Waleed
  Yagoub, Anusha Nagabandi, Abhishek Gupta, and Sergey Levine.
\newblock Steering your diffusion policy with latent space reinforcement
  learning.
\newblock \emph{arXiv preprint arXiv:2506.15799}, 2025.

\bibitem[Wang et~al.(2025)Wang, Zhu, Liu, Yang, Fang, and He]{wang2025vqvla}
Yating Wang, Haoyi Zhu, Mingyu Liu, Jiange Yang, Hao-Shu Fang, and Tong He.
\newblock {VQ-VLA}: Improving vision-language-action models via scaling
  vector-quantized action tokenizers.
\newblock In \emph{IEEE/CVF International Conference on Computer Vision}, 2025.

\bibitem[Wen et~al.(2024)Wen, Zhu, Li, Zhu, Wu, Xu, Liu, Cheng, Shen, Peng,
  Feng, and Tang]{wen2024tinyvla}
Junjie Wen, Yichen Zhu, Jinming Li, Minjie Zhu, Kun Wu, Zhiyuan Xu, Ning Liu,
  Ran Cheng, Chaomin Shen, Yaxin Peng, Feifei Feng, and Jian Tang.
\newblock {TinyVLA}: Towards fast, data-efficient vision-language-action models
  for robotic manipulation.
\newblock \emph{arXiv preprint arXiv:2409.12514}, 2024.

\bibitem[Wu et~al.(2025)Wu, Zhu, Li, Wen, Liu, Xu, and
  Tang]{wu2025discretepolicy}
Kun Wu, Yichen Zhu, Jinming Li, Junjie Wen, Ning Liu, Zhiyuan Xu, and Jian
  Tang.
\newblock Discrete policy: Learning disentangled action space for multi-task
  robotic manipulation.
\newblock In \emph{IEEE International Conference on Robotics and Automation},
  2025.

\bibitem[Xu et~al.(2026{\natexlab{a}})Xu, Chen, Ma, et~al.]{xu2026vidal}
Yuan Xu, Yixiang Chen, Qisen Ma, et~al.
\newblock {ViDAL}: A visual dynamics-grounded action latent space for
  vision-language-action models.
\newblock \emph{arXiv preprint arXiv:2610.08150}, 2026{\natexlab{a}}.

\bibitem[Xu et~al.(2026{\natexlab{b}})Xu, Yang, Jia, Zhang, Li, and
  Zhang]{xu2026edar}
Yuecheng Xu, Tong Yang, Jingkai Jia, Chi Zhang, Xuelong Li, and Wenqiang Zhang.
\newblock {EDAR}: Learning environment-dependent action representations for
  robotic manipulation.
\newblock \emph{arXiv preprint arXiv:2607.11427}, 2026{\natexlab{b}}.

\bibitem[Ye et~al.(2025)Ye, Jang, Jeon, Joo, Yang, Peng, Mandlekar, Tan, Chao,
  Lin, Liden, Lee, Gao, Zettlemoyer, Fox, and Seo]{ye2025lapa}
Seonghyeon Ye, Joel Jang, Byeongguk Jeon, Se~June Joo, Jianwei Yang, Baolin
  Peng, Ajay Mandlekar, Reuben Tan, Yu-Wei Chao, Bill~Yuchen Lin, Lars Liden,
  Kimin Lee, Jianfeng Gao, Luke Zettlemoyer, Dieter Fox, and Minjoon Seo.
\newblock Latent action pretraining from videos.
\newblock In \emph{International Conference on Learning Representations}, 2025.

\bibitem[Ye et~al.(2026)Ye, Ge, Zheng, Gao, Yu, et~al.]{ye2026dreamzero}
Seonghyeon Ye, Yunhao Ge, Kaiyuan Zheng, Shenyuan Gao, Sihyun Yu, et~al.
\newblock World action models are zero-shot policies.
\newblock \emph{arXiv preprint arXiv:2602.15922}, 2026.

\bibitem[Yuan et~al.(2026)Yuan, Dong, Liu, and Zhao]{yuan2026fastwam}
Tianyuan Yuan, Zibin Dong, Yicheng Liu, and Hang Zhao.
\newblock {Fast-WAM}: Do world action models need test-time future imagination?
\newblock \emph{arXiv preprint arXiv:2603.16666}, 2026.

\bibitem[Yuan et~al.(2024)Yuan, Mu, Tao, Fang, Zhang, and
  Su]{yuan2024policydecorator}
Xiu Yuan, Tongzhou Mu, Stone Tao, Yunhao Fang, Mengke Zhang, and Hao Su.
\newblock Policy decorator: Model-agnostic online refinement for large policy
  model.
\newblock \emph{arXiv preprint arXiv:2412.13630}, 2024.

\bibitem[Zhang et~al.(2026)Zhang, Ye, Yang, Chen, Xiang, Yao, Li, Ma, and
  Jia]{zhang2026robotwinphys}
Jiaqi Zhang, Feng Ye, Mingjia Yang, Zhihong Chen, Mingkang Xiang, Xinglin Yao,
  Yanbin Li, Siwei Ma, and Chuanmin Jia.
\newblock {RoboTwin-Phys}: Do {WAMs} and {VLAs} understand the physical world?
\newblock \emph{arXiv preprint arXiv:2609.26292}, 2026.

\bibitem[Zhao et~al.(2026)Zhao, Jiang, An, Jia, and Yang]{zhao2026apex}
Mengfei Zhao, Chenxi Jiang, Tuo An, Jindou Jia, and Jianfei Yang.
\newblock {APEX}: Adaptive policy execution for precise manipulation.
\newblock \emph{arXiv preprint arXiv:2606.16504}, 2026.

\bibitem[Zhao et~al.(2023)Zhao, Kumar, Levine, and Finn]{zhao2023act}
Tony~Z. Zhao, Vikash Kumar, Sergey Levine, and Chelsea Finn.
\newblock Learning fine-grained bimanual manipulation with low-cost hardware.
\newblock In \emph{Robotics: Science and Systems}, 2023.

\bibitem[Zheng et~al.(2025)Zheng, Li, Wang, Liu, Kang, Feng, Zheng, Zou, Chen,
  Zeng, Zhang, Pang, Liu, Wang, and Zhan]{zheng2025xvla}
Jinliang Zheng, Jianxiong Li, Zhihao Wang, Dongxiu Liu, Xirui Kang, Yuchun
  Feng, Yinan Zheng, Jiayin Zou, Yilun Chen, Jia Zeng, Ya-Qin Zhang, Jiangmiao
  Pang, Jingjing Liu, Tai Wang, and Xianyuan Zhan.
\newblock {X-VLA}: Soft-prompted transformer as scalable cross-embodiment
  vision-language-action model.
\newblock \emph{arXiv preprint arXiv:2510.10274}, 2025.

\bibitem[Zheng et~al.(2024)Zheng, Cheng, Daum{\'e}, Huang, and
  Kolobov]{zheng2024prise}
Ruijie Zheng, Ching-An Cheng, Hal Daum{\'e}, III, Furong Huang, and Andrey
  Kolobov.
\newblock {PRISE}: {LLM}-style sequence compression for learning temporal
  action abstractions in control.
\newblock In \emph{International Conference on Machine Learning}, 2024.

\bibitem[Zhou et~al.(2025)Zhou, Liao, Huang, Tang, Otto, Jia, Jiang, Hilber,
  Li, Wang, Ya{\u{g}}murlu, Blank, Reuss, and Lioutikov]{zhou2025beast}
Hongyi Zhou, Weiran Liao, Xi Huang, Yucheng Tang, Fabian Otto, Xiaogang Jia,
  Xinkai Jiang, Simon Hilber, Ge Li, Qian Wang, {\"O}mer~Erdin{\c{c}}
  Ya{\u{g}}murlu, Nils Blank, Moritz Reuss, and Rudolf Lioutikov.
\newblock {BEAST}: Efficient tokenization of b-splines encoded action sequences
  for imitation learning.
\newblock \emph{arXiv preprint arXiv:2506.06072}, 2025.

\bibitem[Zhu et~al.(2025)Zhu, Yu, Feng, Burchfiel, Shah, and Gupta]{zhu2025uwm}
Chuning Zhu, Raymond Yu, Siyuan Feng, Benjamin Burchfiel, Paarth Shah, and
  Abhishek Gupta.
\newblock Unified world models: Coupling video and action diffusion for
  pretraining on large robotic datasets.
\newblock \emph{arXiv preprint arXiv:2504.02792}, 2025.

\bibitem[Zitkovich et~al.(2023)Zitkovich, Yu, Xu, Xu, et~al.]{brohan2023rt2}
Brianna Zitkovich, Tianhe Yu, Sichun Xu, Peng Xu, et~al.
\newblock {RT-2}: Vision-language-action models transfer web knowledge to
  robotic control.
\newblock In \emph{Conference on Robot Learning}, 2023.

\end{thebibliography}
}

\clearpage
\setcounter{page}{1}
\maketitlesupplementary
\appendix
\setcounter{table}{0}
\setcounter{figure}{0}
\setcounter{equation}{0}
\setcounter{algorithm}{0}
\renewcommand{\thetable}{S\arabic{table}}
\renewcommand{\thefigure}{S\arabic{figure}}
\renewcommand{\theequation}{S\arabic{equation}}
\renewcommand{\thealgorithm}{S\arabic{algorithm}}

This supplementary material details the controller perturbation (\cref{sec:supp_perturb}), reports results under different perturbation magnitudes (\cref{sec:supp_magnitude}), and provides implementation details of CGAE, policy fine-tuning, and the baselines (\cref{sec:supp_impl}), as well as of the variants in the adapter-capacity (\cref{sec:supp_capacity}) and compensated-variable (\cref{sec:supp_variants}) ablations.
It concludes with additional qualitative results (\cref{sec:supp_vis}).

\section{Controller perturbation}
\label{sec:supp_perturb}

\paragraph{Perturbed physical quantities.}
Each perturbation modifies the mapping from policy actions to arm motion, while object properties, contact parameters, and the gripper action remain nominal.
LIBERO uses 7-D actions $\mathbf{a}=(\mathbf{a}_{\mathrm{t}},\mathbf{a}_{\mathrm{r}},a_{\mathrm{g}})$, comprising end-effector translation and rotation increments in $[-1,1]$ and a gripper command, executed by an operational-space controller (OSC) at $20$\,Hz.
A perturbation $\theta$ modifies both the OSC inputs and controller parameters.
Input transformations follow the order specified in \cref{tab:supp_chain}.
We first scale the translation and rotation increments by $s_{\mathrm{t}}$ and $s_{\mathrm{r}}$, respectively, then rotate the translation increment by $\phi$ about the world vertical axis, coupling the two horizontal axes.
We next zero translation components with magnitudes below $d$ and clip each component to $[-a_{\max},a_{\max}]$.
In the LIBERO demonstrations, per-axis median translation magnitudes range from $0.14$ to $0.30$. The dead-zone therefore primarily suppresses small corrective motions, whereas saturation limits fast transport motions.
Finally, we delay the transformed action by $\tau$ control steps, using zero-motion actions during the first $\tau$ steps of each episode.
For the controller, we scale the OSC stiffness gains by $\kappa_{\mathrm{p}}$ and recompute the damping gains to preserve the nominal damping ratio.
We also scale the MuJoCo damping of all seven arm joints by $\kappa_{\mathrm{d}}$, inducing configuration-dependent lag.

\paragraph{Sampling and severity.}
For each task under each seed, we sample a base perturbation $\bar{\theta}$ from the distributions in \cref{tab:supp_perturb,tab:supp_perturb_fixed}, using a random generator deterministically initialized from the seed and task.
The severity $s\geq0$ controls the perturbation magnitude, with $s{=}0$ corresponding to the nominal controller and $s{=}1$ to $\bar{\theta}$.
Multiplicative components are interpolated in log space, while the frame rotation scales linearly with $s$.
The dead-zone, saturation, and delay instead use $s'=\min(s,1)$ and remain fixed at their base values for $s\geq1$ (\cref{tab:supp_perturb_fixed}).
These components suppress small motions, clip large actions, and delay execution, respectively.
If they grew further with $s$, many tasks would become infeasible regardless of the policy.
We therefore cap them, so that severities above one amplify only the scaling, rotation, stiffness, and damping perturbations.
The main paper uses $s{=}1.5$.
For each of the three seeds, we independently sample one perturbation per task across all $40$ tasks and hold it fixed throughout that task's $50$ rollouts.
Under a given seed, each task keeps the same base perturbation across severity levels, enabling direct comparisons in \cref{sec:supp_magnitude}.

\begin{table}[t]
  \centering
  \small
  \setlength{\tabcolsep}{3pt}
  \setlength{\abovecaptionskip}{0pt}
  \setlength{\belowcaptionskip}{6pt}
  \caption{\textbf{Perturbed parameters and their effects.}
  The upper block is applied to each action from top to bottom before the OSC. The lower block modifies the controller and the arm.
  $\mathbf{R}_z(\phi)$ is a rotation about the vertical axis, $a_{\mathrm{t},m}$ the $m$-th translation component, $\mathbf{K}_{\mathrm{p}}$ the OSC stiffness gains, and $\mathbf{b}$ the arm-joint damping.}
  \label{tab:supp_chain}
  \begin{tabular}{@{}llc@{}}
    \toprule
    Perturbed parameter & Operation & Emulates \\
    \midrule
    Translation scale $s_{\mathrm{t}}$ & $\mathbf{a}_{\mathrm{t}}\!\leftarrow\! s_{\mathrm{t}}\mathbf{a}_{\mathrm{t}}$ & gain error \\
    Rotation scale $s_{\mathrm{r}}$    & $\mathbf{a}_{\mathrm{r}}\!\leftarrow\! s_{\mathrm{r}}\mathbf{a}_{\mathrm{r}}$ & gain error \\
    Frame rotation $\phi$              & $\mathbf{a}_{\mathrm{t}}\!\leftarrow\!\mathbf{R}_z(\phi)\,\mathbf{a}_{\mathrm{t}}$ & axis coupling \\
    Dead-zone $d$                      & $a_{\mathrm{t},m}\!\leftarrow\! 0$ \,if\, $|a_{\mathrm{t},m}|<d$ & stiction \\
    Saturation $a_{\max}$              & $a_{\mathrm{t},m}\!\leftarrow\!\operatorname{clip}(a_{\mathrm{t},m},\,\pm a_{\max})$ & velocity limit \\
    Delay $\tau$                       & execute $\mathbf{a}$ from $\tau$ steps ago & latency \\
    \midrule
    Stiffness scale $\kappa_{\mathrm{p}}$ & $\mathbf{K}_{\mathrm{p}}\!\leftarrow\!\kappa_{\mathrm{p}}\mathbf{K}_{\mathrm{p}}$ & stiffness error \\
    Damping scale $\kappa_{\mathrm{d}}$   & $\mathbf{b}\!\leftarrow\!\kappa_{\mathrm{d}}\mathbf{b}$ & joint friction \\
    \bottomrule
  \end{tabular}
\end{table}

\begin{table}[t]
  \centering
  \small
  \setlength{\tabcolsep}{4pt}
  \setlength{\abovecaptionskip}{0pt}
  \setlength{\belowcaptionskip}{6pt}
  \caption{\textbf{Severity-independent perturbation parameters.}
  The dead-zone, saturation, and delay keep their base values at $s{=}1.0$, $1.5$, and $2.0$, so their distributions and ranges are the same at all three severities.}
  \label{tab:supp_perturb_fixed}
  \begin{tabular}{lcc}
    \toprule
    Perturbed parameter & Sampling dist. & Range \\
    \midrule
    Dead-zone $d$           & $\mathcal{U}[0.02,0.05]$   & $0.02$--$0.05$ \\
    Saturation $a_{\max}$   & $1-\mathcal{U}[0.10,0.35]$ & $0.65$--$0.90$ \\
    Delay $\tau$ (steps)    & $\mathcal{U}\{0,1,2\}$     & $0$--$2$ \\
    \bottomrule
  \end{tabular}
\end{table}

\begin{table*}[t]
  \centering
  \small
  \setlength{\tabcolsep}{4pt}
  \setlength{\abovecaptionskip}{0pt}
  \setlength{\belowcaptionskip}{6pt}
  \caption{\textbf{Severity-dependent perturbation parameters.}
  Base values (marked by a bar) are sampled once per seed and task from the base distributions, and mapped to severity $s$ as listed.
  Ranges give the minimum and maximum over the $120$ perturbations (three seeds $\times$ $40$ tasks) at each severity.}
  \label{tab:supp_perturb}
  \begin{tabular*}{\textwidth}{@{\hspace{\tabcolsep}\extracolsep{\fill}}lccccc}
    \toprule
    & & & \multicolumn{3}{c}{Range} \\
    \cmidrule{4-6}
    Perturbed parameter & Base dist. & Scaling Rules $s$ &$s{=}1.0$ & $s{=}1.5$ (main paper) & $s{=}2.0$ \\
    \midrule
    Translation scale $s_{\mathrm{t}}$        & $\mathcal{U}[0.75,1.25]$   & $s_{\mathrm{t}}=\bar{s}_{\mathrm{t}}^{\,s}$ & $0.75$--$1.25$  & $0.65$--$1.40$  & $0.56$--$1.56$ \\
    Rotation scale $s_{\mathrm{r}}$           & $\mathcal{U}[0.75,1.25]$   & $s_{\mathrm{r}}=\bar{s}_{\mathrm{r}}^{\,s}$ & $0.76$--$1.24$  & $0.66$--$1.38$  & $0.58$--$1.54$ \\
    Frame rotation $\phi$ ($^\circ$)          & $\mathcal{U}[-10,10]$      & $\phi=s\,\bar{\phi}$ & $-9.9$--$10.0$  & $-14.9$--$15.0$ & $-19.8$--$20.0$ \\
    Stiffness scale $\kappa_{\mathrm{p}}$     & $\log\mathcal{U}[0.6,1.6]$ & $\kappa_{\mathrm{p}}=\bar{\kappa}_{\mathrm{p}}^{\,s}$ & $0.61$--$1.60$  & $0.47$--$2.02$  & $0.37$--$2.55$ \\
    Damping scale $\kappa_{\mathrm{d}}$       & $\mathcal{U}[1.2,2.5]$     & $\kappa_{\mathrm{d}}=\bar{\kappa}_{\mathrm{d}}^{\,s}$ & $1.20$--$2.50$  & $1.32$--$3.94$  & $1.45$--$6.23$ \\
    \bottomrule
  \end{tabular*}
\end{table*}

\section{Perturbation magnitude}
\label{sec:supp_magnitude}

\begin{table*}[t]
  \centering
  \small
  \setlength{\tabcolsep}{4pt}
  \setlength{\abovecaptionskip}{0pt}
  \setlength{\belowcaptionskip}{6pt}
  \caption{\textbf{Results on FastWAM under different perturbation magnitudes.}
  Entries are success rates (\%), given as mean $\pm$ standard deviation over the same three perturbation seeds as in \cref{tab:main_results}, whose FastWAM rows correspond to $s{=}1.5$.
  Results without perturbation are in \cref{tab:standard_libero}.
  Within each severity, \best{red} marks the best result and \secondbest{blue} the second best.}
  \label{tab:supp_magnitude}
  \begin{tabular*}{\textwidth}{@{\hspace{\tabcolsep}\extracolsep{\fill}}clccccc}
    \toprule
    Severity & Method & Spatial & Goal & Object & LIBERO-10 & Avg. \\
    \midrule
    \multirow{3}{*}{$s{=}1.0$}
      & Vanilla FastWAM      & $77.47 \pm 6.52$ & $\secondbest{85.20} \pm 2.43$ & $93.73 \pm 3.71$ & $74.00 \pm 3.90$ & $82.60 \pm 3.45$ \\
      & Ours (CGAE only)     & $\secondbest{86.13} \pm 2.20$ & $84.93 \pm 2.53$ & $\secondbest{95.73} \pm 2.72$ & $\secondbest{85.07} \pm 1.17$ & $\secondbest{87.97} \pm 1.83$ \\
      & Ours (CGAE\,+\,TTCA) & $\best{86.33} \pm 2.16$ & $\best{87.00} \pm 2.23$ & $\best{97.87} \pm 0.42$ & $\best{86.67} \pm 3.69$ & $\best{89.47} \pm 1.39$ \\
    \midrule
    \multirow{3}{*}{$s{=}1.5$}
      & Vanilla FastWAM      & $39.87 \pm 5.00$ & $61.33 \pm 7.40$ & $82.33 \pm 7.22$ & $55.80 \pm 5.79$ & $59.83 \pm 2.41$ \\
      & Ours (CGAE only)     & $\secondbest{58.13} \pm 4.73$ & $\secondbest{65.67} \pm 6.50$ & $\secondbest{90.27} \pm 6.62$ & $\secondbest{72.73} \pm 2.34$ & $\secondbest{71.70} \pm 2.13$ \\
      & Ours (CGAE\,+\,TTCA) & $\best{58.40} \pm 9.80$ & $\best{67.60} \pm 5.00$ & $\best{95.93} \pm 2.23$ & $\best{81.27} \pm 5.01$ & $\best{75.80} \pm 2.05$ \\
    \midrule
    \multirow{3}{*}{$s{=}2.0$}
      & Vanilla FastWAM      & $20.20 \pm 2.46$ & $40.00 \pm 7.48$ & $66.20 \pm 10.54$ & $37.47 \pm 3.32$ & $40.97 \pm 3.56$ \\
      & Ours (CGAE only)     & $\best{33.33} \pm 9.13$ & $\secondbest{46.07} \pm 5.90$ & $\secondbest{77.87} \pm 12.07$ & $\secondbest{55.73} \pm 4.65$ & $\secondbest{53.25} \pm 1.17$ \\
      & Ours (CGAE\,+\,TTCA) & $\secondbest{32.13} \pm 11.72$ & $\best{51.13} \pm 7.70$ & $\best{82.27} \pm 7.82$ & $\best{62.07} \pm 4.17$ & $\best{56.90} \pm 2.86$ \\
    \bottomrule
  \end{tabular*}
  \vspace{-10pt}
\end{table*}

As shown in \cref{tab:supp_magnitude}, we evaluate FastWAM at perturbation severities $s{=}1.0$, $1.5$, and $2.0$, with $s{=}1.5$ matching the main-paper setting.
Vanilla FastWAM's success rate drops from $95.28\%$ without perturbation (\cref{tab:standard_libero}) to $40.97\%$ at $s{=}2.0$, despite unchanged task definitions.
This degradation highlights the sensitivity of action commands to controller deviations, under which the same commands can produce different motions.
CGAE alone improves success by $5.37$, $11.87$, and $12.28$ percentage points, respectively, suggesting that consequence grounding becomes more beneficial as execution departs from the nominal controller.
TTCA provides additional gains of $1.50$, $4.10$, and $3.65$ points, with larger improvements at the two higher severities, consistent with the value of consequence feedback under greater execution mismatch.
The combined gain over vanilla FastWAM increases from $6.87$ points at $s{=}1.0$ to approximately $16$ points at $s{=}1.5$ and $2.0$.
At every severity, the gain is largest on the long-horizon LIBERO-10 suite, consistent with execution errors accumulating across action chunks.

\section{Implementation details}
\label{sec:supp_impl}

\subsection{Consequence-Grounded Action Encoder}
\label{sec:supp_cgae}

\paragraph{Data and consequence labels.}
Each CGAE is trained on the $1{,}712$ demonstrations ($277{,}713$ frames) of the four LIBERO suites, with $5\%$ of the episodes held out for model selection.
Action chunks that extend past the end of an episode are padded by repeating the last action or with zeros, chosen at random during training, and padded steps are masked out of the reconstruction and consequence losses.
The initial robot state $\mathbf{p}_0\in\mathbb{R}^{8}$ concatenates the position of the end-effector, its orientation in axis-angle form, and both gripper-finger positions; it and the actions are normalized per dimension with training-set statistics.
Consequence labels follow \cref{eq:consequence}: we apply the forward kinematics of the Franka Panda to the recorded joint angles, with the tool center point $0.095$\,m beyond the flange, a value fitted by matching per-step FK displacements to the end-effector poses recorded by the simulator.
At each step within a chunk, the consequence comprises the end-effector translation and rotation relative to its initial pose, both expressed in the end-effector frame at the start of the chunk, together with the two gripper-finger positions.
Rotation is represented as a rotation vector.
The same FK and the same tool offset compute $\mathbf{c}^{\mathrm{real}}$ at test time.

\paragraph{Architecture and training.}
$\mathrm{Enc}$, $\mathrm{Dec}$, and $P$ are MLPs with three hidden layers of width $768$.
The latent has the shape of the action chunk, $T\times7$, with $T{=}32$ for FastWAM and $T{=}10$ for $\pi_{0.5}$.
We train \cref{eq:total_loss} for $30$ epochs at batch size $512$, with $\lambda_{\mathrm{KL}}{=}10^{-4}$ and $\lambda_c{=}1$.
The optimizer is AdamW ($\beta{=}(0.9,0.95)$, weight decay $10^{-4}$); its learning rate reaches $3\times10^{-4}$ after $500$ warmup steps and then decays along a cosine schedule.
The policy is trained on the latents $\mathbf{z}$, normalized per dimension.

\subsection{Policy fine-tuning}
\label{sec:supp_finetune}

Both policies start from their released LIBERO checkpoints~\cite{yuan2026fastwam,pi05} and are fine-tuned on the original demonstrations with their native flow-matching objectives, with the normalized CGAE latents replacing actions as targets.
Since the latents have the shape of the native action chunk ($32\times7$ for FastWAM and $10\times7$ for $\pi_{0.5}$), the pretrained action input and output projections are retained.
For FastWAM, the video expert stays frozen and only the action expert is fine-tuned, for $21.7$k steps ($10$ epochs) at batch size $128$. The learning rate starts at $2\times10^{-5}$ and decays along a cosine schedule, the weight decay is $0.01$, and the final checkpoint is used.
For $\pi_{0.5}$, SigLIP and Gemma-2B are frozen and only the action expert is updated for $30$k steps at batch size $256$. The learning rate rises to $2.5\times10^{-5}$ during the first $1$k steps and then follows a cosine schedule down to $2.5\times10^{-6}$; the EMA decay is $0.999$.
At rollout, FastWAM uses $10$ denoising steps and re-plans every $h{=}10$ steps, following its released LIBERO evaluation configuration, while $\pi_{0.5}$ re-plans every $h{=}5$ steps.

\subsection{Baselines}
\label{sec:supp_baselines}

We compare CGAE with FAST~\cite{pertsch2025fast}, VQ-VLA~\cite{wang2025vqvla}, and AFCE~\cite{lin2026afce} on both policy backbones, as reported in \cref{tab:main_results}.
For each policy, the baselines use the same backbone checkpoint, number of fine-tuning steps, and learning rate as CGAE and are evaluated without TTCA.
We adapt each representation to the policies' continuous flow-matching objectives as follows.

\noindent\textbf{FAST.}
Using the released FAST processor, we scale each action dimension to $[-1,1]$ using its $1\%$ and $99\%$ quantiles, apply an orthonormal DCT-II along the temporal axis, and quantize each coefficient $c$ as $\operatorname{round}(10c)$.
The policy denoises the resulting coefficients, normalized per frequency and action dimension.
Since the representation preserves the action-chunk shape, we retain the pretrained action input and output projections.

\noindent\textbf{VQ-VLA.}
We use the released residual-VQ tokenizer pretrained on Open X-Embodiment, RH20T, LIBERO, ManiSkill, and RLBench.
The policy denoises the continuous sum of four residual codebook vectors, yielding a $128$-D representation per $5$-step window.
A $32$-step chunk (FastWAM) is padded to $35$ steps by repeating its last action and encoded as seven windows, whereas a $10$-step chunk ($\pi_{0.5}$) is encoded as two windows.
Predictions are quantized using the residual codebooks before decoding.
We reinitialize the action input and output projections to accommodate the $128$-D representation.

\noindent\textbf{AFCE.}
As no pretrained weights are released, we train the effect codec on LIBERO using the official recipe, modifying only its input and output dimensions and temporal horizon.
The codec combines action chunks, FK-derived end-effector and gripper responses, and DINOv3 visual-change evidence from the agent-view camera into an effect representation $\mathbf{E}\in\mathbb{R}^{T\times256}$.
The policy predicts $\mathbf{E}$ via flow matching using reinitialized action projections, and the codec's state-conditioned decoder maps $\mathbf{E}$ to actions.
For FastWAM, we follow the official policy-training recipe, jointly optimizing the action decoder and including auxiliary decoded-action and gripper losses.
For $\pi_{0.5}$, we freeze the codec and optimize only the policy's flow-matching objective on $\mathbf{E}$.

\section{Adapter-capacity variants}
\label{sec:supp_capacity}
The adapter-capacity ablation in \cref{tab:adapter_capacity} varies only the compensator of the adapter.
All compensators apply \cref{eq:adapter} to each group $k\in\{\mathrm{t},\mathrm{r}\}$ at every chunk step,
\begin{equation}
  \Delta\mathbf{c}_{k,i}=\mathrm{Linear}_k\big(\mathbf{c}^{\mathrm{int}}_{k,i};\psi\big),
  \label{eq:supp_linear}
\end{equation}
where $i$ indexes steps within a chunk. The variants differ in how $\mathrm{Linear}_k(\cdot\,;\psi)$ is implemented.

The 12-parameter compensator implements $\mathrm{Linear}_k$ as a fixed gain $\mathbf{G}_k$, a full $3\times3$ matrix for translation and a diagonal matrix for rotation.
With the per-step increment $\mathbf{d}_{k,i}=\mathbf{c}^{\mathrm{int}}_{k,i}-\mathbf{c}^{\mathrm{int}}_{k,i-1}$ and $\mathbf{c}^{\mathrm{int}}_{k,0}=\mathbf{0}$, it accumulates per-step corrections:
\begin{equation}
  \Delta\mathbf{c}_{k,i}=\sum_{i'\leq i}\mathbf{G}_k\,\mathbf{d}_{k,i'}.
  \label{eq:supp_increments}
\end{equation}
This compensator corrects each increment independently of neighboring steps, applies fixed linear gains, and uses the same correction across robot states.

The 22-parameter compensator extends the 12-parameter variant with an \emph{amplitude-dependent} gain and a \emph{temporal} term, replacing the per-step correction $\mathbf{G}_k\mathbf{d}_{k,i}$ in \cref{eq:supp_increments} with
\begin{equation}
  \bm{\delta}_{k,i}
  = \mathbf{G}_{k,i}\,\mathbf{d}_{k,i}
  + \sum_{j=1}^{3}w_{k,j}
    \big(\mathbf{d}_{k,i+j}-\mathbf{d}_{k,i}\big).
  \label{eq:supp_22}
\end{equation}
The gain $\mathbf{G}_{k,i}$ augments $\mathbf{G}_k$ with a scalar adjustment that varies smoothly with $\|\mathbf{d}_{k,i}\|$, allowing distinct corrections for small and large increments. This introduces four parameters, with separate small- and large-increment gains for translation and rotation.
The temporal term couples each increment to the next three predicted increments using separate weights for translation and rotation (six parameters), accessing the intended consequence through step $h{+}3$ of the predicted chunk.

The 76-parameter compensator further introduces a \emph{state-conditioned} gain,
\begin{equation}
  \bm{\delta}_{k,i} \mathrel{+}=
  \mathbf{G}^{\mathrm{s}}_k(\mathbf{p}_0)\,\mathbf{d}_{k,i},
  \label{eq:supp_cond}
\end{equation}
where $\mathbf{G}^{\mathrm{s}}_k$ is a diagonal gain affine in the normalized initial robot state $\mathbf{p}_0\in\mathbb{R}^{8}$. Its six diagonal entries, three for translation and three for rotation, add $54$ parameters, with eight weights and one bias per entry.
These variants progressively augment fixed linear correction with amplitude-dependent, temporal, and state-conditioned terms. Their comparable performance in \cref{tab:adapter_capacity} suggests limited benefit from the added capacity under the evaluated perturbations.

\section{Compensated-variable variants}
\label{sec:supp_variants}

\begin{figure}[t]
  \centering
  \includegraphics[width=\linewidth]{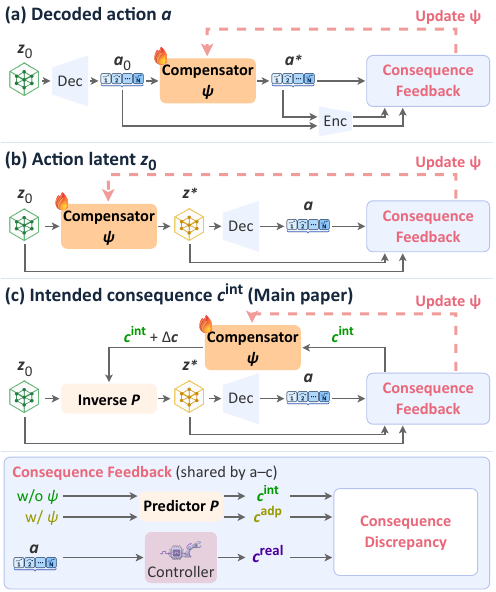}
  \caption{\textbf{Compensated-variable variants.}
  The compensator $\psi$ is applied to (a) the decoded action, (b) the action latent, or (c) the intended consequence, as in the main paper.
  All variants update $\psi$ from the same consequence discrepancy among $\mathbf{c}^{\mathrm{int}}$, $\mathbf{c}^{\mathrm{adp}}$, and $\mathbf{c}^{\mathrm{real}}$.}
  \label{fig:supp_variants}
\end{figure}

As shown in \cref{fig:supp_variants}, the three variants in \cref{tab:ttca_variants} share the same frozen policy, $\mathrm{Enc}$, $\mathrm{Dec}$, and $P$, differing only in whether the compensator $\psi$ acts on the decoded action $\mathbf{a}$, action latent $\mathbf{z}_0$, or intended consequence $\mathbf{c}^{\mathrm{int}}$.
In each variant, $P$ predicts the consequences of the un-adapted and adapted policy outputs, denoted by $\mathbf{c}^{\mathrm{int}}$ and $\mathbf{c}^{\mathrm{adp}}$, respectively.
After executing the adapted action chunk for $h$ steps, we compute $\mathbf{c}^{\mathrm{real}}$ via FK from the recorded joint and gripper states.
These consequences define the target in \cref{eq:target}, and we update $\psi$ after each executed chunk using the discrepancy loss in \cref{eq:disc_loss}.
We zero-initialize $\psi$ for each task and retain its updates across all rollouts of that task.
All variants adapt only the arm motion, leaving gripper commands unchanged.

\noindent\textbf{Decoded action $\mathbf{a}$.}
The compensator acts on the decoded action chunks. We decode the policy latent as $\mathbf{a}_0=\mathrm{Dec}(\mathbf{z}_0)$ and apply a compensator with the same form as in \cref{eq:adapter} to the resulting action chunk (\cref{fig:supp_variants}a),
\begin{equation}
  \begin{aligned}
  \mathbf{a}^{\star}&=\mathbf{a}_0+\Delta\mathbf{a},\\
  \Delta\mathbf{a}_{k}&=\mathrm{Linear}_{k}\big(\mathbf{a}_{0,k};\psi\big),\quad k\in\{\mathrm{t},\mathrm{r}\},
  \end{aligned}
  \label{eq:supp_var_action}
\end{equation}
where $\mathrm{t}$ and $\mathrm{r}$ denote the end-effector translation and rotation increments, respectively.
Since $P$ takes action latents as input, we re-encode the original and adapted chunks before predicting their consequences,
\begin{equation}
  \begin{aligned}
  \mathbf{c}^{\mathrm{int}}&=P\big(\mathrm{Enc}(\mathbf{a}_0),\mathbf{p}_0\big),\\
  \mathbf{c}^{\mathrm{adp}}&=P\big(\mathrm{Enc}(\mathbf{a}^{\star}),\mathbf{p}_0\big),
  \end{aligned}
  \label{eq:supp_var_action_conseq}
\end{equation}
where $\mathrm{Enc}$ is the frozen CGAE encoder defined in \cref{eq:action_encoding}.
Gradients propagate to $\psi$ through $P$ and $\mathrm{Enc}$.

\noindent\textbf{Action latent $\mathbf{z}_0$.}
The compensator acts on the policy latent before decoding (\cref{fig:supp_variants}b):
\begin{equation}
  \mathbf{z}^{\star}=\mathbf{z}_0+\mathrm{Linear}\big(\mathbf{z}_0;\psi\big),
  \label{eq:supp_var_latent}
\end{equation}
where $\mathrm{Linear}$ is a bounded linear map on the latent, and the executed action is $\mathbf{a}=\mathrm{Dec}(\mathbf{z}^{\star})$.
The predictor reads both latents directly, giving $\mathbf{c}^{\mathrm{int}}=P(\mathbf{z}_0,\mathbf{p}_0)$ and $\mathbf{c}^{\mathrm{adp}}=P(\mathbf{z}^{\star},\mathbf{p}_0)$.
Gradients propagate to $\psi$ through $P$ only.

\noindent\textbf{Intended consequence $\mathbf{c}^{\mathrm{int}}$ (main paper).}
The compensator acts on the intended consequence $\mathbf{c}^{\mathrm{int}}=P(\mathbf{z}_0,\mathbf{p}_0)$ by adding $\Delta\mathbf{c}$ as in \cref{eq:adapter}.
The projection in \cref{eq:projection} then maps the compensated target to the adapted latent $\mathbf{z}^{\star}$, as shown in  \cref{fig:supp_variants}c.
We execute $\mathbf{a}=\mathrm{Dec}(\mathbf{z}^{\star})$ and predict the adapted consequence as $\mathbf{c}^{\mathrm{adp}}=P(\mathbf{z}^{\star},\mathbf{p}_0)$.
Gradients propagate to $\psi$ through $P$ and the $K$ unrolled projection steps.

\section{Additional qualitative results}
\label{sec:supp_vis}
\begin{figure*}[p]
  \begin{minipage}[c][\textheight][s]{\textwidth}
  \centering
  \includegraphics[width=0.97\textwidth]{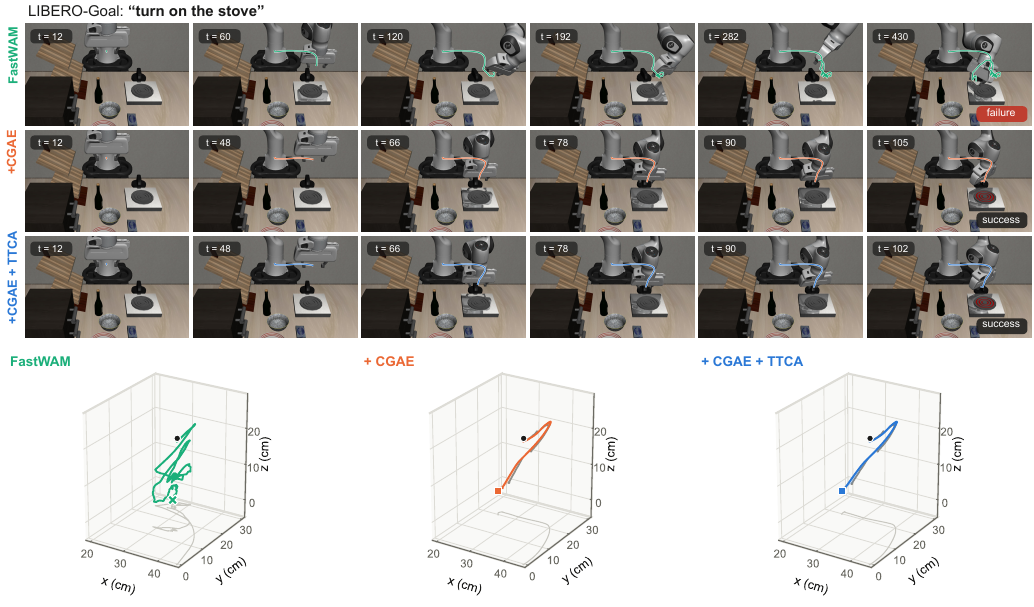}\\[2pt]
  {\small (a) FastWAM}\par
  \vfill
  \includegraphics[width=0.97\textwidth]{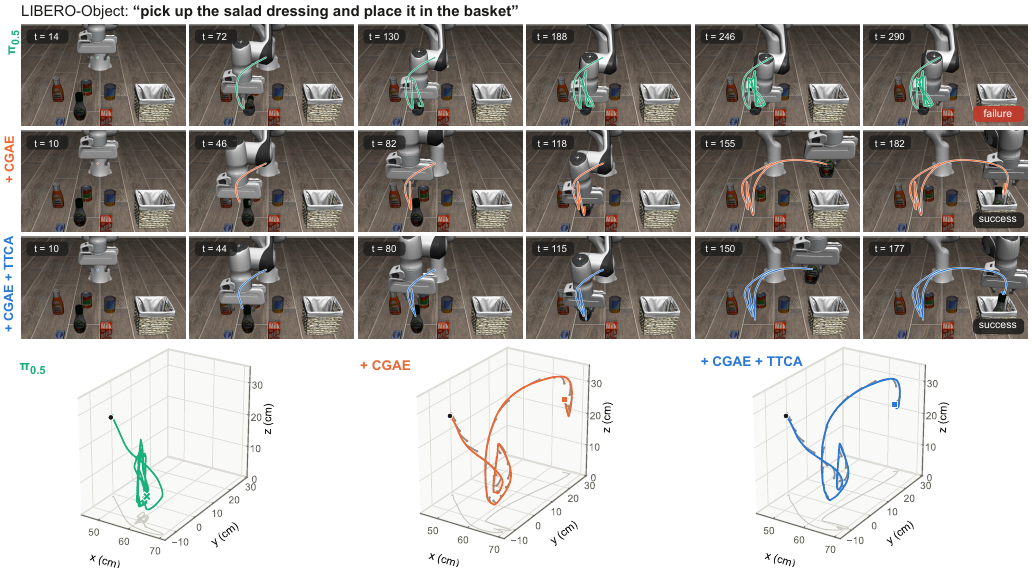}\\[2pt]
  {\small (b) $\pi_{0.5}$}\par
  \vfill
  \caption{\textbf{Additional qualitative comparison under controller perturbation} on (a) FastWAM and (b) $\pi_{0.5}$.
  Top: rollout frames overlaid with the end-effector trace. Bottom: the corresponding end-effector trajectories.
  Gray lines show the intended consequence of each executed action chunk, and colored lines the realized motion.
  Both vanilla policies fail, whereas CGAE alone and CGAE\,+\,TTCA succeed in both cases.}
  \label{fig:supp_vis}
  \end{minipage}
\end{figure*}

As shown in \cref{fig:supp_vis}, both vanilla policies complete the coarse approach but fail during fine positioning near contact, repeatedly retrying around the stove knob in (a) and the salad dressing in (b). With CGAE, both policies succeed along compact trajectories. Adding TTCA yields nearly identical trajectories and comparable completion times, suggesting that it preserves successful behavior when consequence grounding alone suffices.

\end{document}